\documentclass[10pt,twocolumn,letterpaper]{article}

\usepackage[pagenumbers]{cvpr}
\usepackage{xcolor}
\usepackage[table]{xcolor}
\usepackage{graphicx}
\definecolor{darkgreen}{RGB}{0,128,0}

\usepackage{booktabs}
\usepackage{makecell}
\usepackage{graphicx}
\usepackage{booktabs}
\usepackage{tabularx}
\usepackage{cuted}
\usepackage{capt-of}

\usepackage{cuted} 

\usepackage{currfile} 

\usepackage{caption} 

\definecolor{cvprblue}{rgb}{0.21,0.49,0.74}
\usepackage[pagebackref,breaklinks,colorlinks,allcolors=cvprblue]{hyperref}
\usepackage{booktabs}
\usepackage{multirow}
\usepackage{graphicx}

\definecolor{bestcolor}{RGB}{220,70,70}
\definecolor{secondcolor}{RGB}{65,120,200}
\definecolor{thirdcolor}{RGB}{55,155,100}

\title{PersistGS: Persistence-Aware Gaussian Mapping in Changing Environments}

\author{
Fan Guo$^{1,2}$ \quad
Yuhang Lin$^{1}$ \quad
Xingyu Zeng$^{2,*}$ \quad
Xinzhu Ma$^{1,*}$\\[3pt]
$^{1}$Beihang University\\
$^{2}$Shenzhen University of Advanced Technology\\[3pt]
{\tt\small guoffan@buaa.edu.cn, yuhanglin35@163.com}\\
{\tt\small zengxingyu@suat-sz.edu.cn, xinzhuma@buaa.edu.cn}
}

\begin{document}
\maketitle
\begingroup
\renewcommand{\thefootnote}{*}
\footnotetext{Corresponding authors.}
\endgroup
\begin{abstract}
Recent 3D Gaussian Splatting methods have begun to reconstruct dynamic environments, but they still struggle with transient dynamic disturbances and persistent scene changes.
To address this gap, we propose \textbf{PersistGS}, the first unified Gaussian mapping framework that jointly handles both types of scene variations via variation-aware adaptive Gaussian updates.
PersistGS detects change and motion from continuous RGB-D frames to distinguish transient disturbances from persistent scene changes. Guided by the detection results, it adaptively updates the Gaussian map by replacing outdated Gaussians in persistent change areas.
An offline refinement further fuses valid multi-frame observations to improve reconstruction quality.
Furthermore, we introduce FluxScene, a dataset for 3D mapping in complex dynamic environments. Unlike existing datasets, it provides clean ground truth of the latest static scene for RGB-D sequences with both variation types, including synthetic and real-world data.
Experiments show that PersistGS achieves state-of-the-art accuracy and mapping efficiency while maintaining an up-to-date Gaussian map. 
The project page is available at \url{https://github.com/guofan98/PersistGS}.

\end{abstract}    
\section{Introduction}
\label{sec:intro}

\begin{figure*}[!t]
    \centering
    \includegraphics[width=1.0\linewidth]{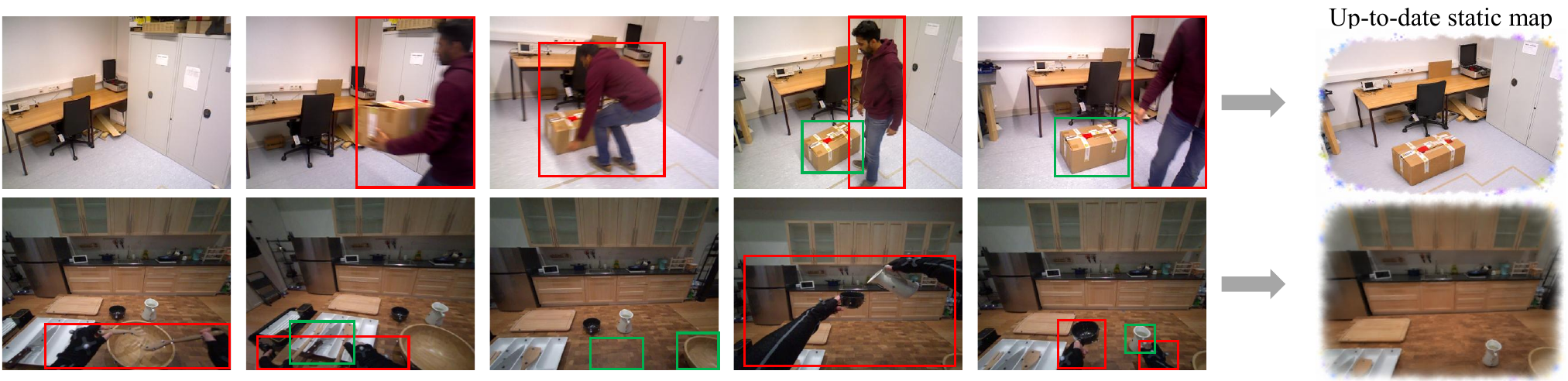}
    \vspace{-15pt}
    \caption{\textbf{Motivation illustration.} Real-world observations contain two types of scene variations: \textcolor{red}{transient dynamic disturbances} and \textcolor{darkgreen}{persistent scene changes}. The top row illustrates a person placing a box, where the \textcolor{red}{moving person} introduces transient disturbances while the \textcolor{darkgreen}{placed box} represents a persistent scene change. 
    The bottom row shows transient \textcolor{red}{hand movements} during object manipulation and persistent changes in \textcolor{darkgreen}{object arrangement}. Our goal is to filter out transient disturbances while incorporating persistent changes into the map to maintain an up-to-date static map. }
    \label{fig:motivation}

\end{figure*}

Accurate and high quality 3D scene representations are fundamental to robot navigation and embodied interaction with real-world environments ~\cite{gu2024conceptgraphs, Huang2026MSGNav, Yang20253DMem}. 3D Gaussian Splatting (3DGS) ~\cite{kerbl20233dgs} has emerged as a promising approach for 3D scene reconstruction, owing to its high rendering capability and efficient explicit scene representation. 

While traditional 3DGS approaches rely on static scenes, recent studies have extended 3DGS to dynamic environments to enable more robust reconstruction and mapping in real-world scenarios~\cite{hu2026sgad, li2025streamgs, wei2024gsfusion, matsuki2024monogs, keetha2024splatam, yan2024gsslam, lee2026morgs, yang2024deformable, wang2025freetimegs, sabour2025spotlesssplats}. Specifically, existing approaches have explored various aspects of dynamic scene reconstruction, including dynamic object removal~\cite{kulhanek2024wildgaussians, sabour2025spotlesssplats,wang2025degauss, wang2025desplat}, detecting and updating scene changes~\cite{he2026vgmapping, ackermann2025cl, zeng2025gaussianupdate, galappaththige2026changes}, and modeling scene dynamics~\cite{wu20244d, yang2024deformable, li2024spacetime, yan2024street}.
However, we argue that scene variations in dynamic environments should be distinguished into two different categories: \emph{transient dynamic disturbances} and \emph{persistent scene changes}. The former refer to temporary motions, such as hand movements during human-object interactions and passing pedestrians (red boxes in Fig.~\ref{fig:motivation}). In contrast, the latter correspond to lasting modifications to the scene, including changes in object relocation, insertion and removal (green boxes in Fig.~\ref{fig:motivation}).
These two types of variations require different treatments: transient disturbances should be filtered out to prevent inconsistent observations, whereas persistent scene changes should be incorporated into the map reconstructing the updated scene state. 
Motivated by this distinction, we formulate online 3D mapping in dynamic environments as a task that jointly filters transient dynamic disturbances and incorporates persistent scene changes, aiming to maintain an accurate and up-to-date representation of the environment.

To this end, we propose \textbf{Persistent-Aware 3DGS Mapping (PersistGS)}, a unified online 3DGS mapping framework, for the first time, that jointly handles transient dynamic disturbances and persistent scene changes in complex dynamic environments.
To separate the transient dynamic disturbances from persistent scene changes, we leverage change detection to identify changed regions and motion detection to identify moving regions. 
We regard motion regions as transient dynamic disturbances that should be filtered out, while the remaining change regions are considered persistent scene changes that should be incorporated into the map.
Based on the distinction, we design a change-motion-aware map updating module to suppress transient dynamic disturbance while incorporating persistent changes into the map.
For persistent change updating, we leverage the geometry information to efficiently and accurately update the Gaussian map while maintaining geometric consistency. 
After online mapping, we perform offline refinement by selecting valid supervision consistent with the latest scene state to further improve reconstruction quality. 
Furthermore, we introduce FluxScene, a new dataset containing both types of scene variations with synthetic and real-world RGB-D sequences, and with clean ground truth (GT) that reflect the latest static scene state without the transient dynamic disturbances.

Extensive experiments on FluxScene demonstrate that PersistGS outperforms existing methods in rendering quality and geometric consistency. In particular, compared with the strongest competitor, our online mapping achieves 4.10dB improvement in PSNR and 46.0\% reduction in Depth L1 error with $30.5\times$ faster.

Our contributions are summarized as follows:
\begin{itemize}
    \item \textbf{PersistGS:} The first 3DGS mapping framework jointly handles transient dynamic disturbances and persistent scene changes, achieving accurate and efficient 3D reconstruction.
    \item \textbf{FluxScene:} The first 3D mapping dataset with transient dynamic disturbances and persistent scene changes, with clean GT that reflect the latest static scene state.
    \item \textbf{Superior Performance:} Experiment results demonstrate our state-of-the-art performance in rendering quality, geometric consistency and efficiency.
\end{itemize}

\section{Related Work}
\label{sec:related work}

\subsection{Online Gaussian Mapping}
Benefiting from its efficient rendering and explicit scene representation, 3DGS~\cite{kerbl20233dgs} has emerged as a promising approach for online dense mapping. Existing methods primarily focus on estimating camera poses and incrementally constructing and optimizing Gaussian maps from sequential RGB-D observations. Early representative works, such as MonoGS~\cite{matsuki2024monogs}, SplaTAM~\cite{keetha2024splatam}, and GS-SLAM~\cite{yan2024gsslam}, progressively expand the map by initializing new Gaussians while optimizing existing ones to improve rendering quality and maintain multi-view consistency. However, most of these methods rely on the assumption of static scenes. In the presence of moving objects or transient disturbances, dynamic content may be incorrectly incorporated into the Gaussian map, leading to geometric artifacts and rendering inconsistencies.

\subsection{Dynamic Object Filtering 3D Reconstruction}
Recovering consistent static 3D scenes from visual observations containing dynamic objects has become an active research field. Existing approaches primarily address this challenge by identifying and suppressing dynamic object or explicitly separating dynamic and static scene representations. Specifically, WildGS~\cite{kulhanek2024wildgaussians} learns pixel-wise uncertainty to generate binary masks that suppress the influence of dynamic regions during reconstruction. DeSplat~\cite{wang2025desplat} employs separate Gaussian representations to model the multi-view consistent static background and view-dependent transient disturbances. DeGauss~\cite{wang2025degauss} further introduces separate static background and dynamic foreground branches, enabling self-supervised dynamic-static decomposition through learned probabilistic masks. Although these methods have achieved significant progress in distractor-free 3D reconstruction, they primarily focus on recovering consistent static scenes rather than continuously maintaining maps in changing environments. When persistent scene changes occur, simply filtering dynamic disturbances is insufficient, the existing map must also be updated to accurately reflect the changed scene state.

\subsection{3D Change Detection and Map Updating}
Beyond transient dynamic disturbances, real-world environments also contain persistent changes, such as object relocation, addition, and removal. Existing studies typically formulate this problem as 3D scene change detection, aiming to identify changes between observations acquired at different times and update the existing 3D map accordingly. Particularly, methods such as 3DGS-CD~\cite{lu20253dgscd}, CL-Splats~\cite{ackermann2025cl}, GaussianUpdate~\cite{zeng2025gaussianupdate}, and O-SCD~\cite{galappaththige2026changes} generally rely on a pre-constructed reference scene to detect changed regions by comparing new observations with the existing map and subsequently update the scene representation. These approaches primarily consider separate observation sessions, where a reference map is first constructed and later updated using observations of the changed scene, typically assuming that the scene remains relatively static during each observation session. In contrast, GaME~\cite{yugay2026game} extends long-term scene adaptation to online incremental Gaussian mapping, enabling continuous map construction and updating from sequential RGB-D observations. However, GaME does not explicitly distinguish transient dynamic disturbances from persistent scene changes, potentially incorporating temporary dynamic content into the map. Our work instead aims to jointly suppress transient disturbances and preserve persistent scene changes within a single mapping process.

\subsection{Dynamic Gaussian Splatting }

Dynamic Gaussian Splatting represents another line of research closely related to our work. Early methods, such as 4D Gaussian Splatting (4DGS)~\cite{wu20244d}, model time-dependent Gaussian deformation fields to reconstruct and render dynamic scenes at different timestamps. Recent studies have further extended 4DGS to SLAM systems. 4DGS-SLAM~\cite{li20254dgsslam} separates Gaussians into static and dynamic components, modeling dynamic Gaussian motion through deformation fields supervised by optical flow for incremental dynamic scene reconstruction. Flow4DGS-SLAM~\cite{wang2026flow4dgs} further leverages optical flow to guide dynamic-static Gaussian separation and provide motion priors for dynamic Gaussians, improving reconstruction quality and efficiency. However, these methods primarily focus on learning time-varying Gaussian representations of dynamic scenes, rather than maintaining an up-to-date static map that continuously adapts to persistent environmental changes.

\section{Problem Formulation}
This work focuses on the problem of map updating from a continuous RGB-D sequence with transient dynamic disturbances and persistent scene changes.
Specifically, given a continuous RGB-D video stream with known camera poses, 
we define the observation at time step $t$ as
\begin{equation}
    \mathcal{O}_t = (I_t, D_t, P_t),
    \label{eq:input}
\end{equation}
where $I_t$, $D_t$, and $P_t$ denote the RGB image, 
depth map, and camera pose at time step $t$, respectively.
Our objective is to maintain an up-to-date 3D Gaussian map $\mathcal{G}_t = \{g_i\}_{i=1}^{N_t}$ at each time step $t$, where $g_i$ denotes an individual 3D Gaussian and $N_t$ is the number of Gaussians in the map.

We jointly consider two types of scene variations: {\it (i)} \emph{transient dynamic disturbances}, caused by moving objects, which should be filtered out; and {\it (ii)} \emph{persistent scene changes}, referring to lasting modifications to the scene,  which should be incorporated into the map to maintain the up-to-date scene representation.
Therefore, our task is to filter transient dynamic disturbances and incorporate persistent scene changes, while progressively expanding and updating the map as new observations arrive, ultimately maintaining an up-to-date 3DGS representation.

\section{Method}
\label{sec:method}

\begin{figure*}
    \centering
    \includegraphics[width=1.0\linewidth]{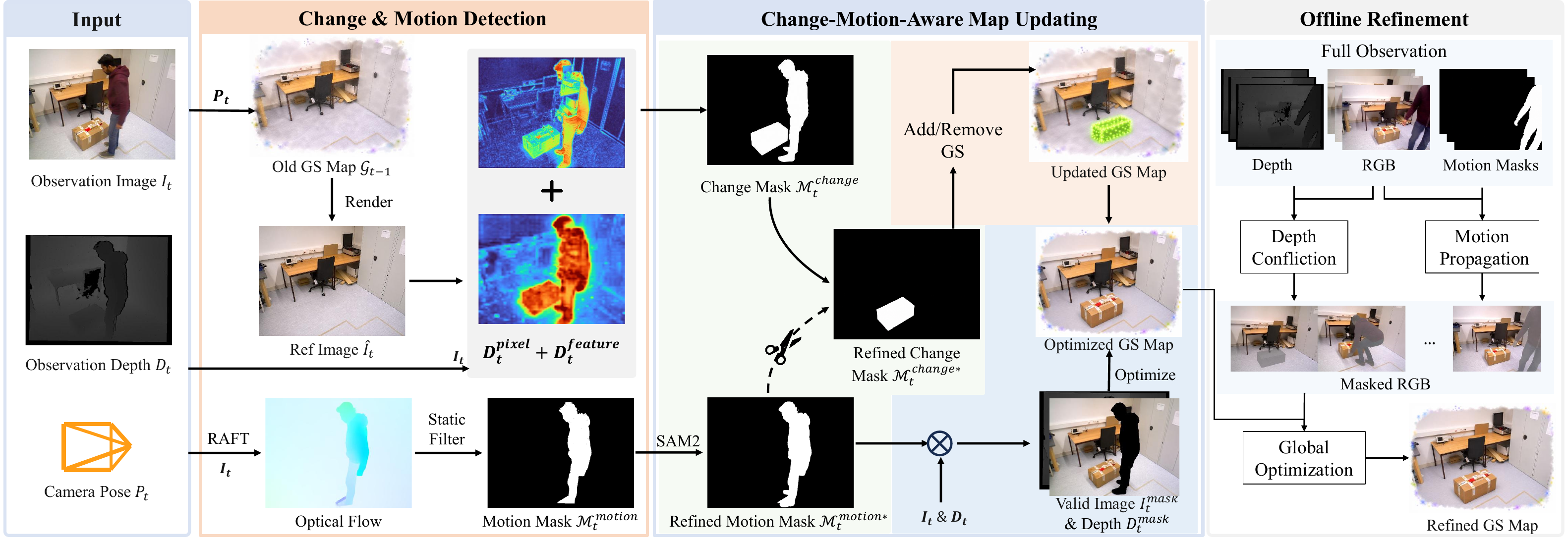}
    \caption{\textbf{Overview of PersistGS.} Given a posed RGB-D video, we first render a reference image from the old 3DGS map with pose, and compare with the observation image to extract change mask. Then we feed the current and the last images to RAFT to estimate optical flow and extract the motion mask. Change and motion masks are refined, and used to update persistent change and optimize the 3DGS map. Finally, we select valid supervision from full observation to refine the 3DGS map further.}
    \label{fig:overview}

\end{figure*}

\subsection{Overview}
\label{subsec:overview}
As illustrated in Fig.~\ref{fig:overview}, our framework consists four components: ({\it i}) Input and Initialization. Given a continuous RGB-D sequence with camera pose, we initialize the Gaussian map from the first observation and update it with following observation. ({\it ii}) Change and Motion Detection. For each new observation, we render a reference image from the current Gaussian map to detect scene changes and leverage optical flow to infer motion area. ({\it iii}) Change-Motion-Aware Map Updating. We refine the change masks and motion masks to distinguish persistent scene changes from transient dynamic disturbances, and we update the 3DGS maps with these masks.
({\it iv}) Offline Refinement. We further refine the 3DGS map through valid supervision selection.

\subsection{Change and Motion Detection}
\label{subsec:detection}

\noindent
\textbf{Change Detection.} 
Following current works~\cite{galappaththige2026changes, galappaththige2025mv3dcd}, we render $\mathcal{G}_{t-1}$ from the new observation camera pose $P_t$ to get reference image $\hat{I_{t}}$, and compare with the new observed RGB image $I_t$ to get change masks. To be specific, we use pixel-level difference to capture fine-grained appearance difference:
\begin{equation}
    D_t^{pixel} = (1 - \lambda) L_1 + \lambda L_{D-SSIM}.
    \label{eq:pixel_diff}
\end{equation}
where \(\lambda\) is set to 0.2 in our experiments.
To capture high-level semantic differences, we use SAM2-Tiny to extract dense features. 
The feature-level difference is computed as the absolute difference between the aggregated feature maps:
\begin{equation}
    D_t^{feature} = \left|
    f_{t}^{ref} - f_{t}
    \right|,
    \label{eq:fea_diff}
\end{equation}
where $f_t^{\mathrm{ref}}$ and $f_t$ denote the feature maps extracted from the reference image $\hat{I_t}$ and the observed RGB image $I_t$, respectively.

The final difference is:
\begin{equation}
    D_t =D_{t}^{pixel} + D_{t}^{feature}.
    \label{eq:diff}
\end{equation}
We then apply a predefined threshold $\tau_{change}$ to obtain the binary change mask $\mathcal{M}_t^{change}$:
\begin{equation}
\mathcal{M}_t^{change}(u,v) =
\mathbb{I}\left[D_t(u,v) > \tau_{change}\right].
\label{eq:change_detection}
\end{equation}

\noindent
\textbf{Motion Detection.} 
We leverage optical flow and camera pose to identify motion regions. Specifically, we first compute the optical flow of static 3D point caused by the camera motion:   
\begin{equation}
    \mathbf{F_{static}}(u,v) = \mathbf{J}\boldsymbol{\xi},
    \label{eq:camera_flow}
\end{equation}
where $\boldsymbol{\xi} =
\begin{bmatrix}
v_x & v_y & v_z & \omega_x & \omega_y & \omega_z
\end{bmatrix}^{\top}$ is the 6-DoF velocity of camera, and $\mathbf{J}$ is image Jacobian matrix.
Besides, we also feed $I_t$ and $I_{t-1}$ to RAFT~\cite{teed2020raft} to get optical flow $\mathbf{F}(u,v)$ between two observation images. And we compute the $L_2$ norm between the two optical flows:
\begin{equation}
    D_{\mathrm{flow}}(u,v) =
\left\|\mathbf{F}(u,v) -
{\mathbf{F_{static}}}(u,v)\right\|_2.
\end{equation}
We then apply an adaptive threshold based on the median absolute deviation (MAD) of the optical flow residuals to obtain the binary motion mask:
\begin{equation}
\mathcal{M}_t^{motion}(u,v) =
\mathbb{I}\left[
D_{\mathrm{flow}}(u,v) > \tau_{motion}
\right],
\end{equation}
\begin{equation}
\tau_{motion} =
\operatorname{median}(D_{\mathrm{flow}})
+ k \operatorname{MAD}(D_{\mathrm{flow}}).
\label{eq:MAD}
\end{equation}

\subsection{Change-Motion-Aware Map Updating}
\label{subsec:updating}

\begin{figure}
    \centering
    \includegraphics[width=1.0\linewidth]{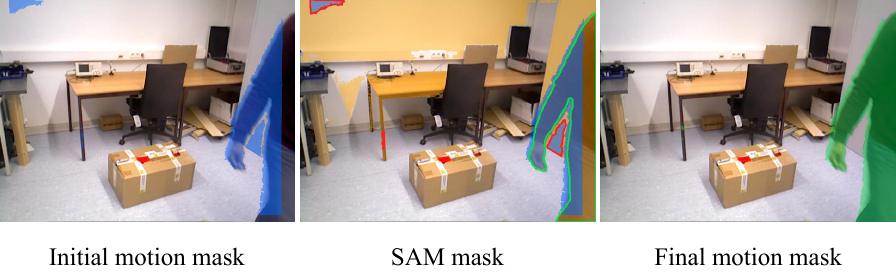}
    \caption{\textbf{Motion mask refinement.} \textcolor{orange}{SAM-generated object masks} are kept (green contours) or discarded (red contours) based on their overlap ratio with the \textcolor{blue}{initial motion mask}, producing the \textcolor{darkgreen}{final refined motion mask}. Best viewed in color. }
    \label{fig:motion}
    \vspace{-10pt}
\end{figure}

\noindent
\textbf{Motion Mask Refinement.}
After obtaining the motion and change masks, we further decouple transient dynamic disturbances from persistent scene changes. Specifically, when motion is detected between two consecutive frames, we consider the corresponding regions as transient dynamic disturbances and exclude them from the current static map update. 
We employ SAM2~\cite{ravi2025sam} to obtain complete object motion masks. As shown in Fig.~\ref{fig:motion}, we only retain the complete object mask when its overlap ratio with the initial motion mask exceeds a threshold $\tau_{sam}$:
\begin{equation}
\mathcal{M}_{t,j}^{motion*} =
\begin{cases}
\mathcal{S}_{t,j}, &
\displaystyle\frac{
|\hat{\mathcal{M}_{t,j}^{motion}} \cap \mathcal{S}_{t,j}|
}{
|\mathcal{S}_{t,j}|
} > \tau_{sam}, \\[8pt]
\varnothing, & \text{otherwise}.
\end{cases}
\label{eq:SAM_motion}
\end{equation}
where $\mathcal{S}_{t,j}$ and $\tau_{sam}$ denote the object mask and predefined threshold.
The final motion mask is merged by:
\begin{equation}
    \mathcal{M}_{t}^{motion*} = \bigcup_j \mathcal{M}_{t,j}^{motion*}.
\end{equation}
Regions within the final motion mask are considered transient dynamic disturbances.

\noindent
\textbf{Change Mask Refinement.}
Change detection captures both transient dynamic disturbances caused by object motion and persistent scene changes, such as object additions, removals and moving out of the camera's view. To retain only persistent scene changes for online map updates, we exclude these motion regions from the original change mask to obtain the final change mask:
\begin{equation}
    \mathcal{M}_t^{change*} = 
    \mathcal{M}_t^{change} \setminus \mathcal{M}_t^{motion*}.
\end{equation}
Regions within the final change mask are considered persistent scene changes.

\noindent
\textbf{Persistent Change Update.}
We regard the regions within the final change mask as persistent scene changes and immediately update the Gaussian map based on the latest observations. We update these regions by removing outdated Gaussians and initializing new Gaussians through back-projecting the observed depth into world coordinates. However, directly removing all Gaussians within the change regions may eliminate background Gaussians that are temporarily occluded. To address this issue, we perform selective Gaussian removal based on depth constraint to preserve the occluded background geometry.

Specifically, we remove Gaussians lying near to the previously visible surface and satisfying the depth constraint imposed by the current observation:
\begin{equation}
\mathcal{G}_t^{remove} =
\left\{
g_i \in \mathcal{G}_{t-1}
\;\middle|\;
\begin{aligned}
& p_i \in \mathcal{M}_t^{change*}\\
& |z_i-\hat{D}_t(p_i)| \leq \tau_d\\
& z_i-D_t(p_i) \leq \tau_d
\end{aligned}
\right\},
\label{eq:depth_constraint}
\end{equation}
where $p_i$ and $z_i$ denote the projected pixel coordinates and camera-coordinate depth of Gaussian $g_i$, respectively. $\hat{D}_t$ denotes the depth rendered from the previous Gaussian map $\mathcal{G}_{t-1}$ at the current camera pose $P_t$, $D_t$ denotes the observed depth, and $\tau_d$ is a predefined depth threshold.

We restrict Gaussian removal within the change masks lying near the previously visible map surface, preventing the incorrect removal of Gaussians behind it. Furthermore, we impose a depth constraint based on the current observation, removing only Gaussians lying in front of or close to the newly observed surface. This prevents the incorrect removal of valid background Gaussians when newly appearing foreground objects temporarily occlude the previous surface.

\noindent
\textbf{Motion Aware Online Optimization.}
After updating Gaussians in the persistent change area, we optimize the full Gaussian map with the new observation. To prevent transient dynamic regions from interfering with map optimization, we exclude motion mask area from supervision and retain the remaining area as valid supervision:
\begin{equation}
    I_t^{mask} = 
    I_t \cap (1-\mathcal{M}_t^{motion*}),
\end{equation}
\begin{equation}
    D_t^{mask} = 
    D_t \cap (1-\mathcal{M}_t^{motion*}).
\end{equation}
During online optimization, we optimize the 3DGS parameters by minimizing the loss:
\begin{equation}
L =
L_{color}(\hat{I_t}, I_t^{mask}) +
L_{depth}(\hat{D_t}, D_t^{mask}),
\label{eq:loss}
\end{equation}
where $\hat{I_t}$ and $\hat{D_t}$ are the rendered and reconstructed depth maps. And the $L_{color}$ and $L_{depth}$ are:
\begin{equation}
    \resizebox{0.85\columnwidth}{!}{$L_{color} = (1-\lambda) L_1(\hat{I_t}, I_t^{mask}) + \lambda (1-SSIM(\hat{I_t}, I_t^{mask})),$}
    \label{eq:color_loss}
\end{equation}
\begin{equation}
    L_{depth} = L_1(\hat{D_t}, D_t^{mask}).
\end{equation}
Furthermore, to prevent incorrect optimization of occluded area, we introduce a Gaussian freezing strategy. Specifically, Gaussians whose center depths are significantly deeper than the visible surface depths are considered occluded. During online optimization, we freeze the parameters of these Gaussians, preserving historical geometry that is not visible in the current observation.

\vspace{-5pt}
\subsection{Offline Map Refinement}
\label{subsec:refine}

Online optimization updates the Gaussian map using the new observation, without considering historical information. To further improve the map quality, we perform offline refinement by using all of historical observations.
However, historical frames contain outdated states resulting from persistent changes and transient dynamic disturbances. Using all historical observations directly will introduce inconsistent supervision. To address this issue, after online optimization, we select valid supervision area from historical frames to refine the Gaussian map.

\noindent
\textbf{Motion Mask Propagation.}
Specifically, for the observation at frame $t$, we exclude the motion mask area as described previously. However, some objects may remain static in earlier frames, resulting in inconsistent supervision from these historical observations. 
Therefore, when motion is detected at frame $t$, we use SAM2 to propagate the corresponding object masks backward to earlier frames, identifying and excluding these area from historical supervision. 

\noindent
\textbf{Depth Conflict Filtering.}
Furthermore, to address inconsistent observation caused by persistent scene changes, we identify depth conflicts between historical and subsequent observations, and exclude the outdated area from historical frames. 
By excluding these invalid observations, we obtain valid supervision area for each frame that are consistent with the latest map state.
The final map is refined by Eq.~\ref{eq:loss} with all frames.

\section{Experiments}
\label{sec:experiments}

\begin{table*}[t]
    \centering
    \caption{Reconstruction quality comparison on FluxScene. The \textcolor{bestcolor}{best}, \textcolor{secondcolor}{second-best}, and \textcolor{thirdcolor}{third-best} are highlighted in different colors.}
    \label{tab:rendring_comparison}

    \begingroup
    \footnotesize
    \renewcommand{\arraystretch}{0.95}
    \setlength{\tabcolsep}{3pt}

    \resizebox{\textwidth}{!}{%
    \begin{tabular}{@{}l|c|*{11}{c}@{}
    }
        \toprule
        \textbf{Subset} & \textbf{Metric}
  
        & \shortstack{\textbf{SplaTAM}\\\cite{keetha2024splatam}}
        & \shortstack{\textbf{MonoGS}\\\cite{matsuki2024monogs}}
        & \shortstack{\textbf{DeSplat}\\\cite{wang2025desplat}}
        & \shortstack{\textbf{DeGauss}\\\cite{wang2025degauss}}
        & \shortstack{\textbf{WildGS}\\\cite{kulhanek2024wildgaussians}}
        & \shortstack{\textbf{GaME}\\\cite{yugay2026game}}
        & \shortstack{\textbf{O-SCD}\\\cite{galappaththige2026changes}}
        & \shortstack{\textbf{Flow4DGS}\\\cite{wang2026flow4dgs}}
        & \shortstack{\textbf{4DGS}\\\cite{li20254dgsslam}}
        & \shortstack{\textbf{Ours}\\\textbf{(Online)}}
        & \shortstack{\textbf{Ours}\\\textbf{(Offline)}} \\
        \midrule

        \multirow{4}{*}{\textbf{ADT-based Synthetic}}
        & PSNR$\uparrow$
        & 22.12 & 20.75 & 23.70 & 19.20
        & \textcolor{thirdcolor}{25.12}
        & 17.51 & 22.04 & 20.05 & 19.69
        & \textcolor{secondcolor}{27.24}
        & \textcolor{bestcolor}{31.32} \\
        
        & SSIM$\uparrow$
        & 0.88 & 0.89 & \textcolor{thirdcolor}{0.93}
        & 0.80 & \textcolor{secondcolor}{0.94}
        & 0.67 & 0.91 & 0.78 & 0.79
        & 0.92 & \textcolor{bestcolor}{0.96} \\
        
        & LPIPS$\downarrow$
        & 0.17 & 0.15 & \textcolor{thirdcolor}{0.10}
        & 0.27 & \textcolor{secondcolor}{0.10}
        & 0.34 & 0.14 & 0.24 & 0.24
        & 0.11 & \textcolor{bestcolor}{0.07} \\

        & Depth L1$\downarrow$
        & 66.73 & 26.77 & 26.37 & 53.69 & \textcolor{thirdcolor}{5.45} & 68.44 & 59.20 & 43.56 & 45.12 & \textcolor{secondcolor}{4.50} & \textcolor{bestcolor}{2.20} \\
  
        \midrule

        \multirow{4}{*}{\textbf{Blender-based Synthetic}}
        & PSNR$\uparrow$ & 19.92 & 18.67 & 18.94 & 15.40 & 19.43 & 17.44 & 20.00 & 22.24 & \textcolor{thirdcolor}{22.56} & \textcolor{secondcolor}{26.97} & \textcolor{bestcolor}{28.04} \\
        & SSIM$\uparrow$ & 0.84 & 0.83 & 0.87 & 0.58 & 0.87 & 0.76 & 0.86 & \textcolor{thirdcolor}{0.89} & 0.89 & \textcolor{secondcolor}{0.90} & \textcolor{bestcolor}{0.94} \\
        & LPIPS$\downarrow$ & 0.26 & 0.22 & 0.19 & 0.53 & 0.19 & 0.26 & 0.23 & \textcolor{thirdcolor}{0.13} & 0.15 & \textcolor{secondcolor}{0.11} & \textcolor{bestcolor}{0.08} \\

        & Depth L1$\downarrow$
        & 68.17 & 57.50 & 79.74 & 148.09 & 44.46 & 73.41 & 127.50 & 22.83 & \textcolor{thirdcolor}{21.67} & \textcolor{secondcolor}{16.39} & \textcolor{bestcolor}{11.74}\\
        
        \midrule

        \multirow{4}{*}{\textbf{Real-world Captures}}
        & PSNR$\uparrow$
        & 17.56 & 14.94 & 16.62 & 13.27 & 16.90
        & 17.32 & 14.82 & 18.43
        & \textcolor{thirdcolor}{19.14}
        & \textcolor{secondcolor}{21.01}
        & \textcolor{bestcolor}{21.84} \\
        
        & SSIM$\uparrow$
        & 0.62 & 0.56 & 0.61 & 0.22 & 0.63
        & 0.57 & 0.52 & 0.61
        & \textcolor{thirdcolor}{0.63}
        & \textcolor{secondcolor}{0.64}
        & \textcolor{bestcolor}{0.67} \\
        
        & LPIPS$\downarrow$
        & 0.38 & 0.46 & 0.33 & 0.67 & 0.38
        & \textcolor{thirdcolor}{0.35}
        & 0.47 & 0.39 & 0.41
        & \textcolor{secondcolor}{0.29}
        & \textcolor{bestcolor}{0.26} \\

        & Depth L1$\downarrow$
        & \textcolor{thirdcolor}{16.91} & 45.10 & 45.80 & 102.66
        & \textcolor{bestcolor}{13.24} & 35.24 & 144.81
        & 26.09 & 22.94 & 16.99
        & \textcolor{secondcolor}{15.00} \\
        
        \midrule

        \multirow{4}{*}{\textbf{Average}}
        & PSNR$\uparrow$
        & 20.74 & 19.21 & 21.15 & 17.12
        & \textcolor{thirdcolor}{22.10}
        & 17.46 & 20.30 & 20.48 & 20.49
        & \textcolor{secondcolor}{26.20}
        & \textcolor{bestcolor}{28.85} \\
        
        & SSIM$\uparrow$
        & 0.83 & 0.82 & 0.86 & 0.64
        & \textcolor{thirdcolor}{0.87}
        & 0.68 & 0.83 & 0.79 & 0.80
        & \textcolor{secondcolor}{0.87}
        & \textcolor{bestcolor}{0.91} \\
        
        & LPIPS$\downarrow$
        & 0.23 & 0.22 & 0.16 & 0.41
        & \textcolor{thirdcolor}{0.17}
        & 0.32 & 0.22 & 0.23 & 0.24
        & \textcolor{secondcolor}{0.14}
        & \textcolor{bestcolor}{0.10} \\

        & Depth L1$\downarrow$
        & 59.51 & 39.05 & 45.78 & 90.27
        & \textcolor{thirdcolor}{18.65}
        & 64.86 & 93.39 & 34.49 & 34.19
        & \textcolor{secondcolor}{10.08}
        & \textcolor{bestcolor}{7.10} \\
        \bottomrule

    \end{tabular}%
    }
    \endgroup
   
\end{table*}

\subsection{Dataset}

\textbf{FluxScene.} 
To our knowledge, no publicly available dataset is currently suitable for our task. Although some existing datasets~\cite{sturm2012TUM, palazzolo2019Bonn, pan2023ADT, trekel2025LILoc, galappaththige2025PASLCD} contain both transient dynamic disturbances and persistent changes within a continuous sequence, they lack clean GT that reflect the latest static scene state without the dynamic disturbances. This makes it difficult to evaluate the reconstruction quality of the up-to-date static map.
To address these requirements, we construct a challenging dataset, \textbf{FluxScene}, containing synthetic and real-world data with transient dynamic disturbances and persistent scene changes. 
Our benchmark comprises 26 sequences across six scenes. 
According to the data sources, we divide FluxScene into three parts: ADT-based, Blender-based and real-world data. 
Specifically, for the ADT-based data, we leverage the publicly available 3D assets from Aria Digital Twin (ADT) ~\cite{pan2023ADT} to reconstruct and re-render 14 sequences containing both transient dynamic disturbances and persistent scene changes in the Apartment scene.
To ensure accurate evaluation, we render clean images of the updated static scenes, with transient disturbances removed, using the same camera poses as GT.  
Furthermore, we construct 8 additional synthetic sequences and their corresponding GT using Blender and publicly available scene assets from Classroom, Barbershop, Living and Kitchen scenes.
To further evaluate the generalization capability of our method in real-world environments, we capture 4 RGB-D sequences using an iPhone over across one indoor scene: Office, and one outdoor scene: Garden. 

\subsection{Metrics}
For quantitative evaluation, we assess the rendering quality with PSNR, SSIM~\cite{wang2004image}, and LPIPS~\cite{zhang2018unreasonable}. To further evaluate the geometric consistency of reconstruction, we assess the depth error using the L1 norm in centimeters.

\subsection{Baselines}
To the best of our knowledge, no existing method directly addresses our task. Therefore, we compare our method with representative approaches from four related categories: ({\it i}) Online Gaussian Mapping: SplaTAM ~\cite{keetha2024splatam} and MonoGS ~\cite{matsuki2024monogs} incrementally construct Gaussian maps from sequential RGB-D observations, typically assuming static scenes. ({\it ii}) Dynamic Filtering 3D Reconstruction: DeSplat ~\cite{wang2025desplat}, DeGauss ~\cite{wang2025degauss}, and WildGS ~\cite{kulhanek2024wildgaussians} aim to reconstruct clean static scenes by removing transient dynamic disturbances. ({\it iii}) 3D Change Detection and Map Updating: GaME ~\cite{yugay2026game} continuously updates Gaussian maps to accommodate changes in the scene. O-SCD ~\cite{galappaththige2026changes} detects changes and updates the scene by comparing new observations with a reference map. ({\it iv}) Dynamic Gaussian Splatting: 4DGS-SLAM ~\cite{li20254dgsslam} and Flow4DGS-SLAM ~\cite{wang2026flow4dgs}  reconstruct dynamic scenes at different time steps.

For fair comparison, we adapt these baselines to our setting while preserving their original modeling strategies. Detailed adaptation settings are provided in the supplementary material. Notably, for baselines with both online and offline versions, we report their offline results for comparison.

\subsection{Main Results}
\vspace{-3pt}
\begin{figure*}
    \centering
    \includegraphics[width=1.0\linewidth]{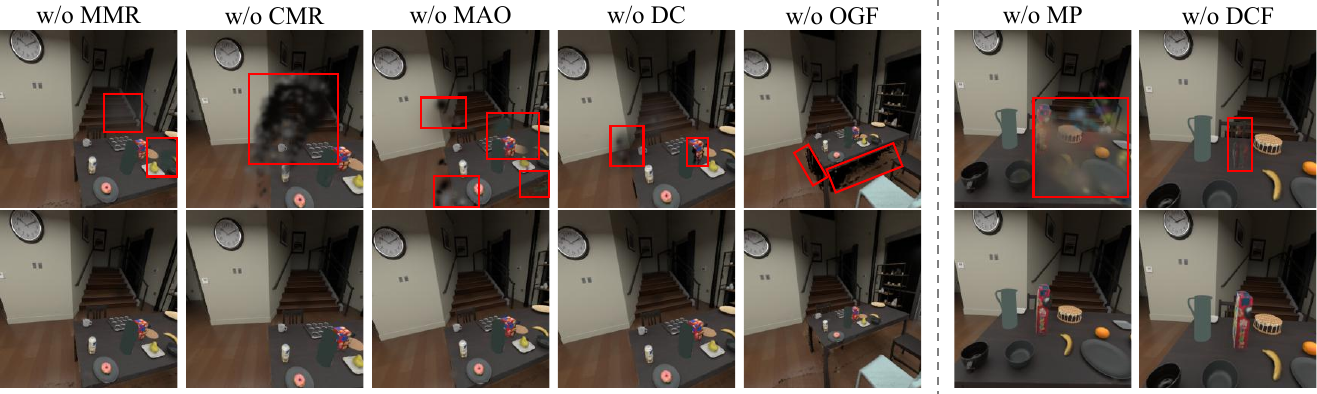}
    \caption{Qualitative ablation results. {\it Left}: Online mapping ablation on an egocentric sequence where a person approaches the table, picks up the kettle, pours water into a cup held in the left hand, takes a drink, and places the kettle back on the table. {\it Right}: Offline refinement ablation on a sequence where a person picks up a snack box, holds it close to the camera on the right side of the view, and then places it on the table. The top row shows the results without individual components, while the bottom row is the corresponding results of our full method. Red boxes highlight incorrectly reconstructed regions. }
   
    \label{fig:ablation_visual}
    
\end{figure*}

\noindent
\textbf{Photometric Renderings.} Table~\ref{tab:rendring_comparison} reports the rendering results on FluxScene.
Our method achieves the best rendering performance, and offline refinement further improves the reconstruction quality. 
Different categories of baselines exhibit varying reconstruction performance across different data subsets. Specifically, disturbance filtering 3D reconstruction methods outperform others on ADT-based synthetic data. In contrast, dynamic Gaussian Splatting methods achieve better performance on Blender-based and real-world data, where disturbance-filtering methods suffer from significant performance degradation. In contrast, our method consistently outperforms all baselines across all data subsets, demonstrating stronger robustness and generalization capabilities. These results also demonstrate the diversity and varying challenges of FluxScene.
Due to space limitations, detailed per-sequence quantitative results are provided in the supplementary material.

\noindent
\textbf{Geometric Consistency.} 
To further evaluate the reconstruction quality, we assess geometric consistency using the depth L1 error, as shown in Table~\ref{tab:rendring_comparison}. Our method achieves the lowest depth error across the dataset, significantly outperforming existing methods. Our online results achieve a 46.0\% reduction in average Depth L1 error compared to the strongest competitor, WildGS ~\cite{kulhanek2024wildgaussians}, demonstrating superior geometric consistency. Offline refinement further achieves a 61.9\% reduction compared to WildGS.
These results further demonstrate that our method not only improves rendering quality but also accurately preserves the scene geometry in the presence of both transient dynamic disturbances and persistent scene changes.

\subsection{Ablation Studies}
\textbf{Online Mapping Ablation.}
We evaluate the effectiveness of the change-motion-aware (CMA) online mapping strategy and its components, as shown in Table~\ref{tab:ab_online}. Compared with the variant without CMA, our full online method improves PSNR by 6.27 dB and reduces the Depth L1 error by 61.2\%, demonstrating the effectiveness of CMA in improving rendering quality and geometric consistency.
We further conduct more ablation studies to analyze the contribution of each component. Specifically, MAO directly determines the supervision of online updating, making it substantially critical to reconstruction quality. As illustrated in Fig.~\ref{fig:ablation_visual}, without MAO, inconsistent supervision accumulates throughout online updating, resulting in widespread ghosting artifacts across the reconstructed scene.
CMR provides a reliable Gaussian removal and initialization in persistent change areas. Without CMR, incorrect Gaussian updates are hard to correct within the limited online optimization, leading to severe reconstruction artifact. In contrast, MMR is used to complete motion masks, mitigating ghosting artifacts caused by partially detected object motion.
Depth constraint (DC) and occluded Gaussian freezing (OGF) improve geometric consistency in scenes with significant occlusions. As illustrated in Fig.~\ref{fig:ablation_visual}, without DC, the Gaussians behind newly placed objects, such as the kettle, are incorrectly removed. Without OGF, the Gaussians in occluded regions, such as the area beneath the table, are incorrectly optimized due to the lack of valid supervision in later frames.

\noindent
\textbf{Offline Refinement Ablation.}
We further evaluate the contribution of valid supervision selection (VSS) offline refinement and its components, as shown in Table~\ref{tab:ab_offline}. Removing VSS decreases PSNR by 4.41 dB and increases Depth L1 error by 7.38 cm, demonstrating the importance of consistent supervision during offline refinement.
Specifically, motion propagation (MP) is used to exclude objects that were previously static but later moved. Without MP, these outdated observation introduce artifacts, as shown in Fig.~\ref{fig:ablation_visual}. Meanwhile, depth conflict filtering (DCF) excludes outdated regions where the depth conflict with the latest state. Without DCF, outdated observations remain in the optimization, resulting in incorrect reconstruction from previous scene states.
\begin{figure*}
    \centering
    \includegraphics[width=1.0\linewidth]{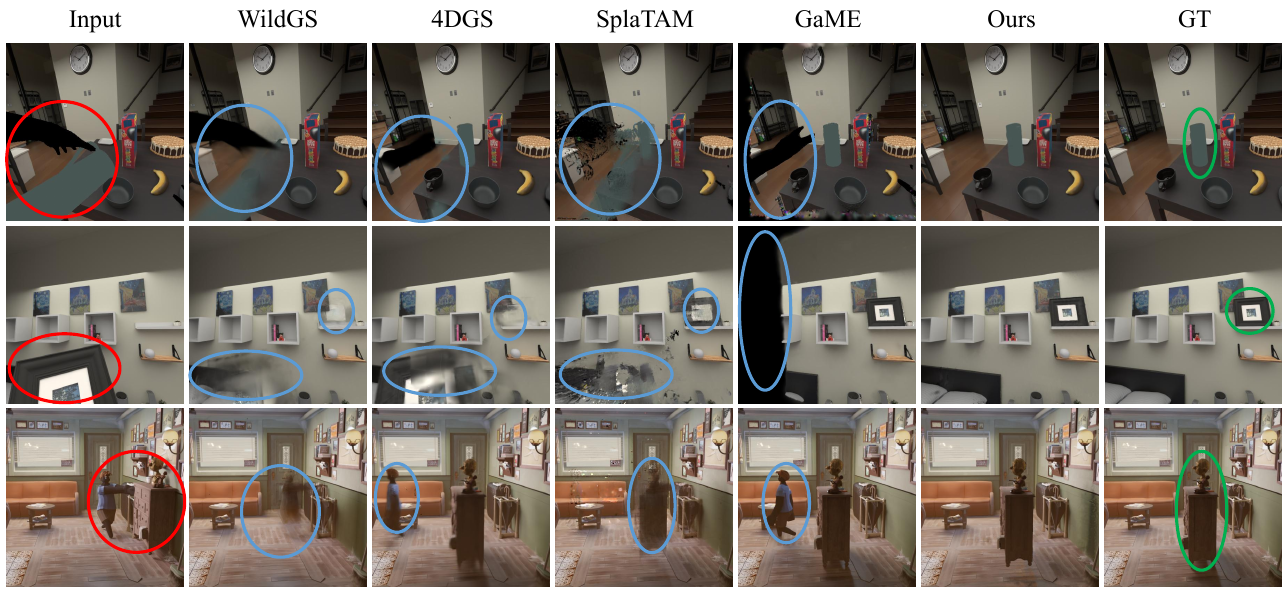}
    \caption{Qualitative comparison on FluxScene. \textcolor{red}{Red}, \textcolor{darkgreen}{green}, and \textcolor{blue}{blue} circles highlight dynamic regions, the final static scene state, and incorrect reconstruction of baselines, respectively.
    Compared with other baselines, our method can correctly removes transient dynamic disturbances and updates persistent scene changes. Please refer to the supplementary video for more qualitative results. }
  
    \label{fig:Visual}
    
\end{figure*}

\begin{table}[t]
\centering
\caption{Ablation study of the online updating
strategy and its individual components.}
\label{tab:ab_online}
\small
\setlength{\tabcolsep}{3.5pt}
\begin{tabular*}{\columnwidth}{
@{\extracolsep{\fill}}lcccc@{}}
\toprule
\textbf{Method} & \textbf{PSNR$\uparrow$} & \textbf{SSIM$\uparrow$}
& \textbf{LPIPS$\downarrow$} & \textbf{Depth L1$\downarrow$} \\
\midrule
w/o CMA
& 19.93 & 0.77 & 0.26 & 25.96 \\
\addlinespace[2pt]
\quad w/o MMR & 25.56 & 0.86 & 0.15 & 10.77 \\
\quad w/o CMR & 22.80 & 0.84 & 0.18 & 16.99 \\
\quad w/o MAO & 21.99 & 0.83 & 0.20 & 18.07 \\
\quad w/o DC  & 25.35 & 0.86 & 0.14 & 12.09 \\
\quad w/o OGF & 25.53 & 0.86 & 0.15 & 10.16 \\
\midrule
\textbf{Ours (Online)}
& \textbf{26.20} & \textbf{0.87}
& \textbf{0.14} & \textbf{10.08} \\
\bottomrule
\end{tabular*}
\end{table}

\begin{table}[t]
\centering
\caption{Ablation study of the offline refinement and its individual components.}
\label{tab:ab_offline}
\small
\setlength{\tabcolsep}{3.5pt}
\begin{tabular*}{\columnwidth}{
@{\extracolsep{\fill}}lcccc@{}}
\toprule
\textbf{Method} & \textbf{PSNR$\uparrow$} & \textbf{SSIM$\uparrow$}
& \textbf{LPIPS$\downarrow$} & \textbf{Depth L1$\downarrow$} \\
\midrule
w/o VSS
& 24.44 & 0.89 & 0.14 & 14.48 \\
\addlinespace[2pt]
\quad w/o MP 
& 25.35 & 0.88 & 0.14 & 14.05 \\
\quad w/o DCF
&25.77 & 0.90& 0.12& 11.81\\
\midrule
\textbf{Ours (Offline)}
& \textbf{28.85}
& \textbf{0.91}
& \textbf{0.10}
& \textbf{7.10} \\
\bottomrule
\end{tabular*}
\vspace{-10pt}
\end{table}

\subsection{Latency Analysis.} 

Table~\ref{tab:fps} reports the computational efficiency and GPU memory consumption of baselines and our method. Our online method achieves 0.61 FPS, maintaining a low GPU memory consumption of 1.84 GB. 
Notably, compared to WildGS~\cite{kulhanek2024wildgaussians}, our method achieves 30.5$\times$ higher FPS with 84.3\% lower GPU memory, while also achieving superior rendering quality and geometric consistency. Although SplaTAM~\cite{keetha2024splatam} achieves higher FPS, its reconstruction quality is much lower than ours.
Furthermore, our offline refinement further improves reconstruction quality while maintaining low runtime GPU memory consumption.
These results demonstrate that our method achieves superior reconstruction quality while maintaining high computational efficiency and low GPU memory consumption.

\begin{table}[t]
    \centering
    \caption{Latency comparison.}
    \label{tab:fps}
    \small
    \renewcommand{\arraystretch}{1.0}
    \setlength{\tabcolsep}{12pt}
    \begin{tabular*}{\columnwidth}{
    @{\extracolsep{\fill}}lcc@{}}
        \toprule
        \textbf{Method} & \textbf{FPS} $\uparrow$ & \textbf{GPU Mem. (GB)} $\downarrow$ \\
        \midrule
        SplaTAM~\cite{keetha2024splatam}        & \textcolor{bestcolor}{0.76} & \textcolor{secondcolor}{1.70} \\
        MonoGS~\cite{matsuki2024monogs}        & 0.23 & \textcolor{bestcolor}{1.16}\\
        DeSplat~\cite{wang2025desplat}        & 0.15 & 3.68 \\
        DeGauss~\cite{wang2025degauss}        & 0.02 & 11.67 \\
        WildGS~\cite{kulhanek2024wildgaussians}         & 0.02 & 11.73\\
        GaME~\cite{yugay2026game}           & 0.09 & 3.69\\
        O-SCD~\cite{galappaththige2026changes}          & \textcolor{thirdcolor}{0.37} & 3.39\\
        Flow4DGS~\cite{wang2026flow4dgs}       & 0.16 & 3.43\\
        4DGS~\cite{li20254dgsslam}           & 0.05 & 4.57\\
        \midrule
        \textbf{Ours (Online/Offline)}  & \textcolor{secondcolor}{0.61}/0.13 & \textcolor{thirdcolor}{1.84/1.51}\\
        \bottomrule
    \end{tabular*}
    \vspace{-10pt}
\end{table}

\subsection{Qualitative Comparisons}

Fig.~\ref{fig:Visual} presents qualitative results on FluxScene. Existing methods exhibit different limitation for transient dynamic disturbances and persistent scene changes. WildGS~\cite{kulhanek2024wildgaussians} can filter some dynamic disturbances but tends to produce blurry area and floats. SplaTAM~\cite{keetha2024splatam} suffers from incomplete geometry and floats. 4DGS~\cite{li20254dgsslam} and GaME~\cite{yugay2026game} retain dynamic parts that should be excluded from the latest static map. In contrast, our method correctly removes transient dynamic disturbances and update persistent scene changes, maintaining a clean and complete latest map.

\section{Conclusion}
\label{sec:conclusion}
In this paper, we proposed PersistGS, the first Gaussian mapping framework jointly handles transient dynamic disturbances and persistent scene updates. 
By distinguishing between different scene variations, PersistGS effectively filters out transient disturbances while update persistent changes to maintain the up-to-date static map.
Furthermore, offline refinement improves reconstruction quality by leveraging valid observations across frames. We also proposed FluxScene, a dataset containing synthetic and real-world sequences with both types of scene variations.
Experimental results demonstrate that PersistGS achieves superior rendering quality, geometric consistency, and training efficiency in changing environments.

\subsection*{LLM use statement}
\label{sec:ai-use}
ChatGPT was used for language polishing and grammar checking, assisting with code debugging and optimization. In addition, generative AI were used to create illustrative figures for visual presentation in Fig.~\ref{fig:motivation}, but not represent experimental results. All AI-assisted edits were reviewed, verified, and revised by the authors, who take full responsibility for all technical claims and experimental results.

{
    \small
    \bibliographystyle{ieeenat_fullname}
    \bibliography{main}
}

\clearpage
\setcounter{section}{0}
\renewcommand{\thesection}{\Alph{section}}

\setcounter{figure}{0}
\renewcommand{\thefigure}{S\arabic{figure}}

\setcounter{table}{0}
\renewcommand{\thetable}{S\arabic{table}}

\setcounter{equation}{0}
\renewcommand{\theequation}{S\arabic{equation}}

\setcounter{page}{1}
\maketitlesupplementary

\begin{strip}
    \centering
    \includegraphics[width=1.0\linewidth]{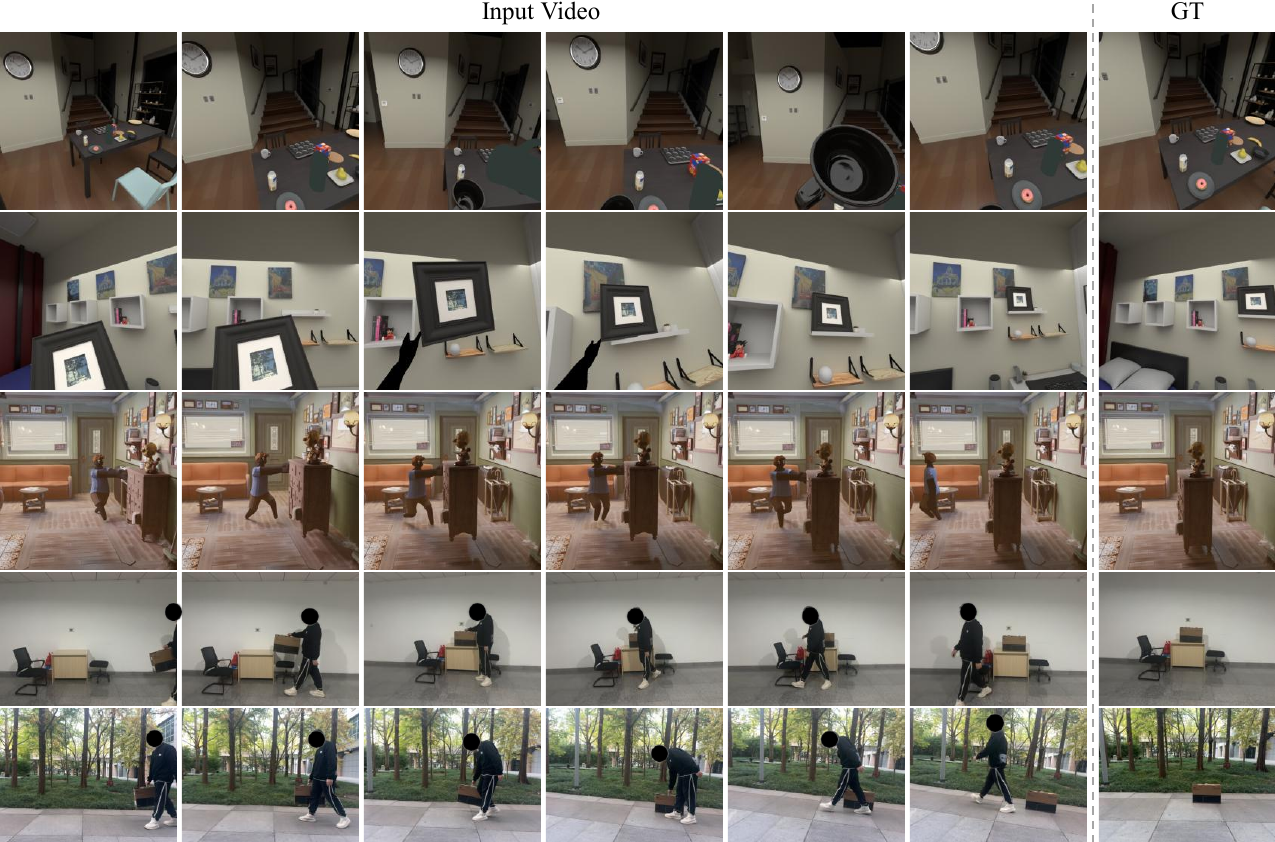}
    \captionof{figure}{\textbf{Visualization of representative sequences in FluxScene.} The left shows the input videos, while the right shows the clean GT. The GT excludes transient dynamic disturbances and preserves persistent scene changes, representing the latest static scene state. Human faces in the real-world sequences are obscured to preserve anonymity during review.}
    \label{fig:dataset}
\end{strip}

\begin{table*}[t]
    \centering
    \caption{Overview of the FluxScene dataset.}
    \label{tab:fluxscene_overview}
    \small
    \renewcommand{\arraystretch}{1.2}
    \begin{tabular*}{\textwidth}{@{\extracolsep{\fill}} l l c c c}
        \toprule
        \textbf{Data Source} &
        \textbf{Scene} &
        \textbf{Sequences} &
        \textbf{Type} &
        \textbf{Total Frames} \\
        \midrule

        ADT-based
        & Apartment
        & 14
        & Synthetic
        & 1400 \\

        Blender-based
        & \makecell[l]{Classroom, Barbershop,\\ Living, Kitchen}
        & 8
        & Synthetic
        & 800 \\

        Real-world
        & Office (Indoor), Garden (Outdoor)
        & 4
        & Real-world
        & 155 \\

        \midrule
        \textbf{Total}
        & \textbf{7 Scenes}
        & \textbf{26}
        & \textbf{22 Synthetic + 4 Real}
        & \textbf{2355} \\
        \bottomrule
    \end{tabular*}
\end{table*}

In this supplementary material, we provide additional dataset details (Sec.~\ref{sec:data}), implementation and evaluation settings (Sec.~\ref{sec:imple}), additional ablation studies (Sec.~\ref{sec:ablation}), and more quantitative results (Sec.~\ref{sec:qunati}). We also provide supplementary videos to further demonstrate the effectiveness of PersistGS.

\section{Additional FluxScene Details}
\label{sec:data}
\noindent
\textbf{FluxScene Composition.}
As shown in Tab.~\ref{tab:fluxscene_overview}, FluxScene comprises 26 sequences across seven scenes. According to the sources, we divide FluxScene into three parts: ADT-based, Blender-based and real-world data.
Fig.~\ref{fig:dataset} shows several representative examples from FluxScene. 
For ADT-based and Blender-based synthetic data, we use same camera poses to render ground truth images without transient dynamic disturbances of the updated static scene. For real-world sequences, it is impractical to capture ground truth observations at exactly the same camera poses as the original input sequences. Therefore, we separately capture the updated static scenes from camera poses close to the original trajectories.

\noindent
\textbf{Comparison with Existing Datasets.}
As shown in Tab.~\ref{tab:dataset_comparison}, existing datasets focus on dynamic scene reconstruction, scene change detection, or long-term scene localization.  Although some datasets contain both transient dynamic disturbances and persistent scene changes in continuous observation sequences, they lack clean ground truth that reflects the latest static scene state without transient dynamic disturbances.
Consequently, existing datasets make it difficult to evaluate both the ability to filter out dynamic disturbances and incorporate persistent scene changes into the map under a changing environment.
To satisfy these requirements, we construct FluxScene, a dataset designed for online 3D scene mapping in changing environment. Unlike existing dataset, FluxScene contain both types of scene variations. 
In designing FluxScene, we consider the following requirements:
{\it (i)} \textbf{Joint Scene Variations.} Include both transient dynamic disturbances and persistent scene changes, enabling the evaluation of the ability to handle both types of variations within the same sequence.
{\it (ii)} \textbf{Clean Ground Truth.} Provide clean ground truth that excludes transient dynamic disturbances while preserving persistent scene changes, enabling accurate evaluation of reconstruction quality.
{\it (iii)} \textbf{Continuous RGB-D Observations.}  Provide continuous RGB-D video sequences with ongoing scene variations to evaluate the ability of methods to incrementally update the map during online mapping.

\begin{table}[t]
\centering
\caption{Comparison of datasets in changing environments. Transient disturbances and persistent changes are considered within a continuous sequence.}
\label{tab:dataset_comparison}
\renewcommand{\arraystretch}{1.15}
\setlength{\tabcolsep}{3pt}
\small
\begin{tabular*}{\columnwidth}{@{\extracolsep{\fill}}lccc@{}}
\toprule
\textbf{Dataset} &
\shortstack{\textbf{Dynamic}\\\textbf{Disturbances}} &
\shortstack{\textbf{Persistent}\\\textbf{Changes}} &
\shortstack{\textbf{Clean}\\\textbf{Static GT}} \\
\midrule
TUM RGB-D ~\cite{sturm2012TUM}  & $\checkmark$ & $\checkmark$            & $\times$ \\
Bonn RGB-D ~\cite{palazzolo2019Bonn} & $\checkmark$ & $\checkmark$ & $\times$ \\
ADT ~\cite{pan2023ADT}       & $\checkmark$ & $\checkmark$ & $\times$ \\ 
LILocBench ~\cite{trekel2025LILoc}  & $\checkmark$ & $\times $            & $\times$ \\
PASLCD  ~\cite{galappaththige2025PASLCD}  & $\times$     & $\times$     & $\times$ \\
\midrule
\textbf{FluxScene (Ours)}
                  & $\checkmark$ & $\checkmark$ & $\checkmark$ \\
\bottomrule
\end{tabular*}
\end{table}

\section{Implementation Details}
\label{sec:imple}
\begin{table}[t]
\centering
\caption{Parameter settings and their corresponding equations.}
\label{tab:parameters}
\small
\setlength{\tabcolsep}{4pt}
\renewcommand{\arraystretch}{1.15}
\begin{tabular*}{\columnwidth}{@{\extracolsep{\fill}}lcl@{}}
\toprule
Parameter & Value & Equation \\
\midrule
$\lambda$ & 0.2
& Eq.~\ref{eq:pixel_diff}, Eq.~\ref{eq:color_loss}\\

$\tau_{\mathrm{change}}$ & 0.5
& Eq.~\ref{eq:change_detection} \\

$k$ & 5.0
& Eq.~\ref{eq:MAD} \\

$\tau_{\mathrm{sam}}$ & 0.5
& Eq.~\ref{eq:SAM_motion}\\

$\tau_d$ & 0.08
& Eq.~\ref{eq:depth_constraint} \\

\bottomrule
\end{tabular*}
\end{table}

\begin{table}[t]
\centering
\caption{Effects of historical supervision.}
\label{tab:history_ablation}

\renewcommand{\arraystretch}{1.2}
\setlength{\tabcolsep}{5pt}

\resizebox{\columnwidth}{!}{
\begin{tabular}{lcccccc}
\toprule

\textbf{Method}
& \textbf{Offline}
& \textbf{PSNR}$\uparrow$
& \textbf{SSIM}$\uparrow$
& \textbf{LPIPS}$\downarrow$
& \textbf{Depth L1}$\downarrow$
& \textbf{FPS}$\uparrow$ \\

\midrule

CFO
& $\times$ & 26.20 & 0.87& 0.14&10.08 &0.61 \\

CFO
& $\checkmark$ &28.85 &0.91 &0.10 &7.10 &0.13 \\

\midrule

HS
& $\times$ & 29.00 & 0.91 & 0.09 & 6.71 & 0.08\\

HS
& $\checkmark$ & 29.14 & 0.91 & 0.09 & 6.57 & 0.05 \\

\midrule

AHF
& $\times$ & 28.43 & 0.90 & 0.10 & 7.72 & 0.08 \\

\bottomrule
\end{tabular}
}
\end{table}

\textbf{Baseline Adaption.} For fair comparison, we adapt all baselines to our setting while preserving their original modeling strategies.
Specifically, all baselines are provided with the given camera poses as input, without performing additional pose estimation. For methods that involve both online mapping and offline refinement, such as MonoGS~\cite{matsuki2024monogs}, GaME~\cite{yugay2026game}, WildGS~\cite{kulhanek2024wildgaussians}, Flow4DGS~\cite{wang2026flow4dgs} and 4DGS~\cite{li20254dgsslam}, we report the runtime of the online stage to evaluate online efficiency, while reporting the reconstruction metrics obtained after offline refinement to reflect the final reconstruction quality. 

For O-SCD~\cite{galappaththige2026changes}, we first provide all observations to pre-construct a Gaussian map, serving as the reference map. We then feed the observations frame by frame to detect changes relative to the reference map and update the map. The rendering performance is evaluated using the final updated Gaussian map. The reported runtime includes both the initial map construction and the online change detection and reconstruction. For Flow4DGS~\cite{wang2026flow4dgs} and 4DGS~\cite{li20254dgsslam}, we use the Gaussian representation at the final timestamp to render the evaluation views.

\begin{table*}[t]
    \centering
    \caption{Quantitative comparison on Real data.}
    \label{tab:real_report}

    \begingroup
    \footnotesize
    \renewcommand{\arraystretch}{0.95}
    \setlength{\tabcolsep}{3pt}

    \begin{tabular*}{\textwidth}{
        @{\extracolsep{\fill}}l|c|*{11}{c}@{}
    }
        \toprule
        \textbf{Sequence} & \textbf{Metric}
        & \textbf{SplaTAM}
        & \textbf{MonoGS}
        & \textbf{DeSplat}
        & \textbf{DeGauss}
        & \textbf{WildGS}
        & \textbf{GaME}
        & \textbf{O-SCD}
        & \textbf{Flow4DGS}
        & \textbf{4DGS}
        & \shortstack{\textbf{Ours}\\\textbf{(Online)}}
        & \shortstack{\textbf{Ours}\\\textbf{(Offline)}} \\
        \midrule

        \multirow{3}{*}{garden-move}
        & PSNR$\uparrow$ & 16.74 & 15.19 & 16.10 & 13.24 & 15.45 & 16.82 & 12.56 & 17.74 & \textcolor{thirdcolor}{18.22} & \textcolor{secondcolor}{20.36} & \textcolor{bestcolor}{20.75} \\
        & SSIM$\uparrow$ & \textcolor{secondcolor}{0.50} & 0.46 & 0.46 & 0.16 & 0.51 & 0.43 & 0.28 & 0.48 & \textcolor{bestcolor}{0.51} & 0.49 & \textcolor{thirdcolor}{0.50} \\
        & LPIPS$\downarrow$ & 0.36 & 0.48 & 0.39 & 0.66 & 0.37 & \textcolor{thirdcolor}{0.33} & 0.57 & 0.43 & 0.47 & \textcolor{secondcolor}{0.28} & \textcolor{bestcolor}{0.27} \\
        & Depth L1$\downarrow$ & \textcolor{thirdcolor}{12.73} & 29.81 & 26.97 & 90.38
        & \textcolor{bestcolor}{10.97} & 35.61 & 142.54 & 30.17
        & 25.76
        & 13.15
        & \textcolor{secondcolor}{12.37} \\
        \midrule

        \multirow{3}{*}{garden-place}

        & PSNR$\uparrow$
        & 18.51 & 17.58 & 18.29 & 14.78 & 18.77
        & 17.04 & 17.78 & 18.32 & \textcolor{thirdcolor}{19.64}
        & \textcolor{secondcolor}{20.96}
        & \textcolor{bestcolor}{21.53} \\
        
        & SSIM$\uparrow$
        & \textcolor{secondcolor}{0.56} & 0.48 & 0.48 & 0.14 & 0.51
        & 0.42 & 0.46 & 0.46 & 0.49
        & \textcolor{thirdcolor}{0.55}
        & \textcolor{bestcolor}{0.59} \\
        
        & LPIPS$\downarrow$
        & \textcolor{thirdcolor}{0.35} & 0.41 & 0.31 & 0.66 & 0.36
        & 0.42 & 0.39 & 0.46 & 0.41
        & \textcolor{secondcolor}{0.25}
        & \textcolor{bestcolor}{0.24} \\

        & Depth L1$\downarrow$ & \textcolor{secondcolor}{18.39} & 54.05 & 49.94 & 149.13
        & \textcolor{bestcolor}{16.85} & 46.10 & 126.87 & 40.38
        & 36.76
        & 28.71
        & \textcolor{thirdcolor}{27.30} \\
        \midrule

        \multirow{4}{*}{office-move}
        & PSNR$\uparrow$
        & 16.66 & 13.49 & 14.60 & 12.47 & 16.41
        & 15.33 & 14.14 & 18.11 & \textcolor{thirdcolor}{19.06}
        & \textcolor{secondcolor}{19.60} & \textcolor{bestcolor}{20.27} \\
        
        & SSIM$\uparrow$
        & 0.69 & 0.60 & 0.69 & 0.21 & \textcolor{thirdcolor}{0.74}
        & 0.63 & 0.63 & 0.70 & \textcolor{secondcolor}{0.76}
        & 0.73 & \textcolor{bestcolor}{0.76} \\
        
        & LPIPS$\downarrow$
        & 0.40 & 0.49 & 0.35 & 0.72 & 0.35
        & 0.40 & 0.47 & 0.37 & \textcolor{secondcolor}{0.33}
        & \textcolor{thirdcolor}{0.34} & \textcolor{bestcolor}{0.30} \\
        & Depth L1$\downarrow$ & 22.11 & 47.91 & 62.97 & 89.81
        & 15.88 & 43.26 & 153.03 & 21.44
        & \textcolor{thirdcolor}{15.43}
        & \textcolor{secondcolor}{13.95}
        & \textcolor{bestcolor}{11.72} \\
        \midrule

        \multirow{4}{*}{office-place}
        & PSNR$\uparrow$
        & 18.32 & 13.48 & 17.49 & 12.57 & 16.96
        & \textcolor{thirdcolor}{20.07} & 14.80 & 19.56 & 19.65
        & \textcolor{secondcolor}{23.12} & \textcolor{bestcolor}{24.82} \\
        
        & SSIM$\uparrow$
        & 0.72 & 0.69 & \textcolor{thirdcolor}{0.80} & 0.36 & 0.74
        & \textcolor{secondcolor}{0.81} & 0.69 & 0.79 & 0.76
        & 0.78 & \textcolor{bestcolor}{0.83} \\
        
        & LPIPS$\downarrow$
        & 0.41 & 0.46 & 0.29 & 0.63 & 0.44
        & \textcolor{secondcolor}{0.23} & 0.44 & 0.29 & 0.43
        & \textcolor{thirdcolor}{0.28} & \textcolor{bestcolor}{0.23} \\

        & Depth L1$\downarrow$ & 14.40 & 48.61 & 43.32 & 81.31
        & \textcolor{secondcolor}{9.26} & 15.98 & 156.79 & 12.36
        & 13.80
        & \textcolor{thirdcolor}{12.13}
        & \textcolor{bestcolor}{8.61} \\
        \midrule

        \multirow{3}{*}{Average}

        & PSNR$\uparrow$
        & 17.56 & 14.94 & 16.62 & 13.27 & 16.90
        & 17.32 & 14.82 & 18.43
        & \textcolor{thirdcolor}{19.14}
        & \textcolor{secondcolor}{21.01}
        & \textcolor{bestcolor}{21.84} \\
        
        & SSIM$\uparrow$
        & 0.62 & 0.56 & 0.61 & 0.22 & 0.63
        & 0.57 & 0.52 & 0.61
        & \textcolor{thirdcolor}{0.63}
        & \textcolor{secondcolor}{0.64}
        & \textcolor{bestcolor}{0.67} \\
        
        & LPIPS$\downarrow$
        & 0.38 & 0.46 & 0.33 & 0.67 & 0.38
        & \textcolor{thirdcolor}{0.35}
        & 0.47 & 0.39 & 0.41
        & \textcolor{secondcolor}{0.29}
        & \textcolor{bestcolor}{0.26} \\

        & Depth L1$\downarrow$
        & \textcolor{thirdcolor}{16.91} & 45.10 & 45.80 & 102.66
        & \textcolor{bestcolor}{13.24} & 35.24 & 144.81
        & 26.09 & 22.94 & 16.99
        & \textcolor{secondcolor}{15.00} \\
        \bottomrule

    \end{tabular*}
    \endgroup
\end{table*}
    
\noindent
\textbf{Parameter Settings.} 
We initialize PersistGS from an empty Gaussian map and optimize the first frame for 200 iterations. During online mapping, each subsequent frame is optimized for 30 iterations. After processing the entire sequence, we further perform offline refinement for 30 iterations. We summarize the key parameter settings of PersistGS in Tab.~\ref{tab:parameters}.
All experiments are conducted on a single NVIDIA GeForce RTX 3080 Ti.

\section{More Ablation}
\label{sec:ablation}
Tab.~\ref{tab:history_ablation} compare different online optimization: ({\it i}) Current Frame Only (CFO), our default strategy, optimizes the 3DGS map using only the current observation. ({\it ii}) Historical Sampling (HS), randomly samples historical frames for additional supervision. ({\it iii}) All Historical Frames (AHF), optimizes the map using all previous observations. Incorporating historical frames further improve reconstruction quality, but at the cost of 7.6$\times$ processing time. After offline refinement, our CFO strategy achieves comparable reconstruction quality. Therefore we adopt CFO optimization for online efficiency and offline refinement improved reconstruction quality.

\section{Full Quantitative Results}
\label{sec:qunati}
Tab. ~\ref{tab:real_report}, ~\ref{tab:ADT_report} and ~\ref{tab:Blender_report}  report the per-sequence quantitative results on the real-world, ADT-based and Blender-based subsets of FluxScene, respectively. 
The \textcolor{bestcolor}{best}, \textcolor{secondcolor}{second-best}, and \textcolor{thirdcolor}{third-best} are highlighted in different colors in all tables. All values are rounded to two decimal places, while rankings are determined using the original unrounded values.
On ADT-based subset, Flow4DGS~\cite{wang2026flow4dgs} and 4DGS~\cite{li20254dgsslam} fail to initialize. To account for these failures, we assign PSNR and SSIM values of 0 and an LPIPS value of 1, and for Depth L1, we assume an all-zero predicted depth map.

\begin{table*}[t]
    \centering
    \caption{Quantitative comparison on ADT data.}
    \label{tab:ADT_report}

    \begingroup
    \footnotesize
    \renewcommand{\arraystretch}{0.95}
    \setlength{\tabcolsep}{3pt}

    \begin{tabular*}{\textwidth}{
        @{\extracolsep{\fill}}l|c|*{11}{c}@{}
    }
        \toprule
        \textbf{Sequence} & \textbf{Metric}
        & \textbf{SplaTAM}
        & \textbf{MonoGS}
        & \textbf{DeSplat}
        & \textbf{DeGauss}
        & \textbf{WildGS}
        & \textbf{GaME}
        & \textbf{O-SCD}
        & \textbf{Flow4DGS}
        & \textbf{4DGS}
        & \shortstack{\textbf{Ours}\\\textbf{(Online)}}
        & \shortstack{\textbf{Ours}\\\textbf{(Offline)}} \\
        \midrule

        \multirow{4}{*}{meal-131}
        & PSNR$\uparrow$ & 20.06 & 19.79 & 21.22 & 21.21 & \textcolor{thirdcolor}{22.72} & 11.97 & 21.35 & 22.20 & 20.10 & \textcolor{secondcolor}{23.73} & \textcolor{bestcolor}{26.27} \\
        
        & SSIM$\uparrow$ & 0.79 & 0.83 & 0.85 & 0.87
        & \textcolor{secondcolor}{0.90} & 0.32 & 0.87
        & \textcolor{thirdcolor}{0.89}
        & 0.85 & 0.84
        & \textcolor{bestcolor}{0.91} \\
        
        & LPIPS$\downarrow$ & 0.25 & 0.22 & 0.19 & 0.20
        & \textcolor{secondcolor}{0.14}
        & 0.65 & 0.19
        & \textcolor{thirdcolor}{0.14}
        & 0.22 & 0.20
        & \textcolor{bestcolor}{0.11} \\
        
        & Depth L1$\downarrow$ & 160.60 & 47.02 & 61.83 & 51.44 &\textcolor{secondcolor}{10.11}
        & 165.56 & 80.33
        & \textcolor{thirdcolor}{10.89}
        & 31.48
        & 14.60
        & \textcolor{bestcolor}{5.23} \\
        \midrule

        \multirow{4}{*}{meal-132}
        & PSNR$\uparrow$ & 24.62 & 22.33 & \textcolor{thirdcolor}{25.46} & 23.17 & 24.51 & 18.57 & 23.51 & -- & -- & \textcolor{secondcolor}{26.33} & \textcolor{bestcolor}{32.22} \\
        
        & SSIM$\uparrow$ & 0.93 & 0.92 & \textcolor{secondcolor}{0.95} & 0.91 & \textcolor{thirdcolor}{0.94} & 0.77 & 0.92 & -- & -- & 0.90 & \textcolor{bestcolor}{0.96} \\

        & LPIPS$\downarrow$ & 0.10 & 0.12 & \textcolor{secondcolor}{0.07} & 0.14 & \textcolor{thirdcolor}{0.09} & 0.26 & 0.13 & -- & -- & 0.11 & \textcolor{bestcolor}{0.06} \\
        
        & Depth L1$\downarrow$ & 27.82 & 20.07 & 18.15 & 35.24
        & \textcolor{thirdcolor}{8.58} & 40.83 & 85.12 & 285.16 & 285.16
        & \textcolor{secondcolor}{2.78} & \textcolor{bestcolor}{1.85} \\
        \midrule

        \multirow{4}{*}{meal-138}
        & PSNR$\uparrow$ & 33.04 & 26.72 & 31.48 & 10.47 & \textcolor{thirdcolor}{33.97} & 25.87 & 30.40 & 32.40 & 33.49 & \textcolor{secondcolor}{34.56} & \textcolor{bestcolor}{39.97} \\
        
        & SSIM$\uparrow$ 
        & 0.97 & 0.93
        & 0.97 & 0.25
        & \textcolor{thirdcolor}{0.98} & 0.88
        & 0.97
        & 0.97
        & \textcolor{secondcolor}{0.98}
        & 0.97
        & \textcolor{bestcolor}{0.99} \\
        
        & LPIPS$\downarrow$
        & 0.04 & 0.09
        & 0.05 & 0.82
        & \textcolor{secondcolor}{0.03}
        & 0.11 & 0.07 & 0.05
        & 0.04
        & \textcolor{thirdcolor}{0.04}
        & \textcolor{bestcolor}{0.02} \\
        
        & Depth L1$\downarrow$ & 82.86 & 17.77 & 22.54 & 152.61
        & \textcolor{secondcolor}{1.22} & 30.93 & 49.70 & 4.88 & 2.46
        & \textcolor{thirdcolor}{1.51} & \textcolor{bestcolor}{1.02} \\
        \midrule

        \multirow{4}{*}{golden-skeleton}
        & PSNR$\uparrow$ & 22.40 & 22.74 & 24.49 & 20.94 & \textcolor{thirdcolor}{24.63} & 15.47 & 22.44 & 19.44 & 23.87 & \textcolor{secondcolor}{30.59} & \textcolor{bestcolor}{34.87} \\
        
        & SSIM$\uparrow$
        & 0.86 & 0.92 & 0.93 & 0.86
        & \textcolor{thirdcolor}{0.94} & 0.67 & 0.90 & 0.83 & 0.92
        & \textcolor{secondcolor}{0.95}
        & \textcolor{bestcolor}{0.98} \\
        
        & LPIPS$\downarrow$
        & 0.20 & 0.12
        & \textcolor{thirdcolor}{0.09}
        & 0.18 & 0.10 & 0.36 & 0.14 & 0.21 & 0.11
        & \textcolor{secondcolor}{0.09}
        & \textcolor{bestcolor}{0.06} \\
                
        & Depth L1$\downarrow$ & 18.40 & 8.83 & 15.85 & 22.94
        & \textcolor{thirdcolor}{1.32} & 45.04 & 35.91 & 14.90 & 4.28
        & \textcolor{secondcolor}{1.13} & \textcolor{bestcolor}{0.86} \\
        \midrule

        \multirow{4}{*}{meal-ske-131}
        & PSNR$\uparrow$ & 21.16 & 20.79 & 27.26 & 23.37 & \textcolor{thirdcolor}{28.64} & 12.85 & 24.68 & 21.01 & 20.67 & \textcolor{secondcolor}{29.33} & \textcolor{bestcolor}{33.34} \\

        & SSIM$\uparrow$ & 0.86 & 0.89
        & \textcolor{secondcolor}{0.96}
        & 0.93
        & \textcolor{thirdcolor}{0.96}
        & 0.41 & 0.94 & 0.88 & 0.89 & 0.93
        & \textcolor{bestcolor}{0.96} \\
        
        & LPIPS$\downarrow$ & 0.20 & 0.16
        & \textcolor{secondcolor}{0.06}
        & 0.11
        & \textcolor{thirdcolor}{0.06}
        & 0.63 & 0.10 & 0.19 & 0.18 & 0.10
        & \textcolor{bestcolor}{0.05} \\
        
        & Depth L1$\downarrow$ & 132.59 & 47.97 & 20.93 & 38.89
        & \textcolor{secondcolor}{2.79} & 210.50 & 99.11 & 27.32 & 29.10
        & \textcolor{thirdcolor}{4.86} & \textcolor{bestcolor}{2.39} \\
        \midrule

        \multirow{4}{*}{meal-ske-133-1}
        & PSNR$\uparrow$ & 21.54 & 18.72 & 25.07 & 18.00 & 25.58 & 18.95 & 20.00 & 25.51 & \textcolor{thirdcolor}{28.21} & \textcolor{secondcolor}{30.37} & \textcolor{bestcolor}{35.22} \\
        
       & SSIM$\uparrow$ & 0.83 & 0.82 & 0.93 & 0.79 & 0.93 & 0.77 & 0.85 & 0.93
        & \textcolor{secondcolor}{0.95}
        & \textcolor{thirdcolor}{0.94}
        & \textcolor{bestcolor}{0.98} \\
        
        & LPIPS$\downarrow$ & 0.24 & 0.24 & 0.10 & 0.28 & 0.12 & 0.28 & 0.22
        & \textcolor{thirdcolor}{0.07}
        & \textcolor{secondcolor}{0.06}
        & 0.08
        & \textcolor{bestcolor}{0.03} \\
        
        & Depth L1$\downarrow$ & 34.84 & 38.10 & 25.90 & 84.12
        & 5.73 & 23.73 & 76.76 & \textcolor{thirdcolor}{2.72}
        & \textcolor{secondcolor}{2.58} & 5.14 & \textcolor{bestcolor}{1.67} \\
        \midrule

        \multirow{4}{*}{meal-ske-133-2}
        & PSNR$\uparrow$ & 23.67 & 22.62 & \textcolor{thirdcolor}{25.79} & 21.06 & 24.74 & 19.56 & 23.44 & 23.14 & 24.59 & \textcolor{secondcolor}{31.35} & \textcolor{bestcolor}{37.22}  \\
        
        & SSIM$\uparrow$ & 0.92 & 0.92
        & \textcolor{thirdcolor}{0.96}
        & 0.87 & 0.94 & 0.80 & 0.93 & 0.93 & 0.95
        & \textcolor{secondcolor}{0.96}
        & \textcolor{bestcolor}{0.98} \\
        
        & LPIPS$\downarrow$ & 0.14 & 0.15 & 0.07 & 0.21 & 0.10 & 0.23 & 0.13 & 0.10
        & \textcolor{thirdcolor}{0.06}
        & \textcolor{secondcolor}{0.06}
        & \textcolor{bestcolor}{0.03} \\
        
        & Depth L1$\downarrow$ & 37.03 & 34.45 & 24.95 & 84.65
        & 15.20 & 39.76 & 64.61 & 5.66
        & \textcolor{secondcolor}{2.56} & \textcolor{thirdcolor}{3.87}
        & \textcolor{bestcolor}{1.08} \\
        \midrule

        \multirow{4}{*}{meal-ske-133-3}
        & PSNR$\uparrow$ & 24.45 & 24.60 & 27.14 & 20.74 & 27.78 & 18.61 & 24.27 & \textcolor{secondcolor}{30.25} & 25.95 & \textcolor{thirdcolor}{29.76} & \textcolor{bestcolor}{32.12} \\
        
        & SSIM$\uparrow$ & 0.94 & 0.95
        & \textcolor{thirdcolor}{0.97}
        & 0.86
        & \textcolor{secondcolor}{0.97}
        & 0.83 & 0.94 & 0.97 & 0.97 & 0.95
        & \textcolor{bestcolor}{0.97} \\
        
        & LPIPS$\downarrow$ & 0.10 & 0.07
        & \textcolor{thirdcolor}{0.05}
        & 0.25
        & \textcolor{secondcolor}{0.05}
        & 0.22 & 0.11 & 0.05 & 0.05 & 0.06
        & \textcolor{bestcolor}{0.04} \\
        
        & Depth L1$\downarrow$ & 17.81 & 10.96 & 22.85 & 61.48
        & \textcolor{bestcolor}{1.19} & 22.73 & 47.92 & 1.84 & 2.64
        & \textcolor{thirdcolor}{1.74} & \textcolor{secondcolor}{1.28} \\
        \midrule

        \multirow{4}{*}{clean-134}
        & PSNR$\uparrow$ & 19.08 & 17.18 & 17.10 & \textcolor{secondcolor}{23.78} & 19.50 & 11.72 & 17.34 & 17.32 & 15.29 & \textcolor{thirdcolor}{22.37} & \textcolor{bestcolor}{28.42} \\

        & SSIM$\uparrow$ & 0.92 & 0.94 & 0.95
        & \textcolor{bestcolor}{0.97}
        & \textcolor{secondcolor}{0.96}
        & 0.56 & 0.94 & 0.91 & 0.92 & 0.88
        & \textcolor{thirdcolor}{0.95} \\
        
        & LPIPS$\downarrow$ & 0.12 & 0.09 & 0.08
        & \textcolor{bestcolor}{0.05}
        & \textcolor{thirdcolor}{0.06}
        & 0.43 & 0.09 & 0.12 & 0.12 & 0.16
        & \textcolor{secondcolor}{0.06} \\
        
        & Depth L1$\downarrow$ & 96.27 & 17.03 & 18.57 & 11.52
        & \textcolor{secondcolor}{2.43} & 72.98 & 31.53 & 3.69 & 8.38
        & \textcolor{thirdcolor}{3.45} & \textcolor{bestcolor}{2.07} \\
        \midrule

        \multirow{4}{*}{meal-133}
        & PSNR$\uparrow$ & 22.77 & 21.34 & \textcolor{thirdcolor}{24.04} & 20.90 & \textcolor{secondcolor}{24.31} & 14.57 & 22.22 & 21.00 & 23.02 & 23.35 & \textcolor{bestcolor}{25.99} \\
        
        & SSIM$\uparrow$ & 0.89 & 0.89
        & \textcolor{secondcolor}{0.93}
        & 0.85
        & \textcolor{thirdcolor}{0.92}
        & 0.69 & 0.89 & 0.88 & 0.91 & 0.90
        & \textcolor{bestcolor}{0.94} \\
        
        & LPIPS$\downarrow$ & 0.12 & 0.11
        & \textcolor{secondcolor}{0.07}
        & 0.18
        & \textcolor{thirdcolor}{0.08}
        & 0.32 & 0.13 & 0.12 & 0.10 & 0.13
        & \textcolor{bestcolor}{0.07} \\
        
        & Depth L1$\downarrow$ & 25.79 & 26.55 & 24.64 & 74.74
        & \textcolor{thirdcolor}{4.66} & 35.32 & 77.01 & 7.82 & 9.02
        & \textcolor{secondcolor}{4.61} & \textcolor{bestcolor}{2.85} \\
        \midrule

        \multirow{4}{*}{decoration-ske-131}
        & PSNR$\uparrow$ & 15.02 & 14.68 & 14.98 & 13.77 & 15.00 & 13.41 & 14.62 & \textcolor{thirdcolor}{15.11} & \textcolor{thirdcolor}{15.11} & \textcolor{secondcolor}{15.86} & \textcolor{bestcolor}{17.33} \\
        
        & SSIM$\uparrow$ & 0.81 & 0.82 & 0.83 & 0.78 & 0.84 & 0.74 & 0.83
        & \textcolor{thirdcolor}{0.85}
        & 0.83
        & \textcolor{secondcolor}{0.87}
        & \textcolor{bestcolor}{0.90} \\
        
        & LPIPS$\downarrow$ & 0.31 & 0.29 & 0.27 & 0.36 & 0.25 & 0.27 & 0.28
        & \textcolor{thirdcolor}{0.23}
        & 0.27
        & \textcolor{secondcolor}{0.21}
        & \textcolor{bestcolor}{0.16} \\
        
        & Depth L1$\downarrow$ & 42.67 & 22.80 & 41.73 & 30.57
        & 14.56 & 20.44 & 35.65 & \textcolor{thirdcolor}{9.31} & 13.87
        & \textcolor{secondcolor}{4.86} & \textcolor{bestcolor}{3.40} \\
        \midrule

        \multirow{4}{*}{decoration-ske-132}
        & PSNR$\uparrow$ & 23.88 & 19.68 & 23.77 & 14.53 & 30.78 & \textcolor{secondcolor}{35.95} & 22.73 & \textcolor{thirdcolor}{32.85} & 22.63 &31.78 & \textcolor{bestcolor}{38.69} \\
        
        & SSIM$\uparrow$ & 0.93 & 0.89 & 0.96 & 0.57
        & \textcolor{secondcolor}{0.97}
        & 0.92 & 0.93
        & \textcolor{thirdcolor}{0.97}
        & 0.93 & 0.96
        & \textcolor{bestcolor}{0.98} \\
        
        & LPIPS$\downarrow$ & 0.13 & 0.17 & 0.07 & 0.61
        & \textcolor{thirdcolor}{0.05}
        & 0.08 & 0.11
        & \textcolor{secondcolor}{0.05}
        & 0.11 & 0.07
        & \textcolor{bestcolor}{0.03} \\
        
        & Depth L1$\downarrow$ & 43.51 & 23.44 & 19.86 & 21.34
        & \textcolor{thirdcolor}{1.68} & 12.43 & 20.84 & 2.28 & 6.98
        & \textcolor{secondcolor}{0.53} & \textcolor{bestcolor}{0.37} \\
        \midrule

        \multirow{4}{*}{decoration-ske-134}
        & PSNR$\uparrow$ & 16.79 & 16.76 & 20.07 & 16.90 & \textcolor{secondcolor}{23.65} & 10.56 & 18.33 & -- & -- & \textcolor{thirdcolor}{22.01} & \textcolor{bestcolor}{24.52} \\
        
        & SSIM$\uparrow$ & 0.77 & 0.83
        & \textcolor{thirdcolor}{0.90}
        & 0.87
        & \textcolor{bestcolor}{0.93}
        & 0.21 & 0.89 & -- & -- & 0.88
        & \textcolor{secondcolor}{0.92} \\
        
        & LPIPS$\downarrow$ & 0.32 & 0.24
        & \textcolor{secondcolor}{0.15}
        & 0.20
        & \textcolor{bestcolor}{0.12}
        & 0.71 & 0.18 & -- & -- & 0.21
        & \textcolor{secondcolor}{0.15} \\
        
        & Depth L1$\downarrow$ & 195.69 & 53.12 & 40.82 & 59.00
        & \textcolor{bestcolor}{5.22} & 210.72 & 90.02 & 231.21 & 231.21
        & \textcolor{thirdcolor}{13.06} & \textcolor{secondcolor}{5.95} \\
        \midrule

        \multirow{4}{*}{meal-sample}
        
        & PSNR$\uparrow$
        & 21.23 & 22.52 & 23.95 & 20.02
        & \textcolor{thirdcolor}{25.81} & 17.15 & 23.26
        & 20.48 & 22.78
        & \textcolor{secondcolor}{29.94}
        & \textcolor{bestcolor}{32.30} \\
        
        & SSIM$\uparrow$
        & 0.91 & 0.93 & \textcolor{thirdcolor}{0.94}
        & 0.84 & \textcolor{secondcolor}{0.95}
        & 0.77 & 0.92 & 0.91 & 0.93
        & 0.94 & \textcolor{bestcolor}{0.96} \\
        
        & LPIPS$\downarrow$
        & 0.12 & 0.10 & 0.09 & 0.19
        & \textcolor{thirdcolor}{0.08}
        & 0.25 & 0.12 & 0.10 & 0.10
        & \textcolor{secondcolor}{0.08}
        & \textcolor{bestcolor}{0.06} \\
        & Depth L1$\downarrow$ & 18.28 & 6.70 & 10.60 & 23.05
        & \textcolor{thirdcolor}{1.66} & 27.23 & 34.34 & 2.10 & 1.89
        & \textcolor{secondcolor}{0.81} & \textcolor{bestcolor}{0.75} \\
        \midrule

        \multirow{4}{*}{Average}

        & PSNR$\uparrow$
        & 22.12 & 20.75 & 23.70 & 19.20
        & \textcolor{thirdcolor}{25.12}
        & 17.51 & 22.04 & 20.05 & 19.69
        & \textcolor{secondcolor}{27.24}
        & \textcolor{bestcolor}{31.32} \\
        
        & SSIM$\uparrow$
        & 0.88 & 0.89 & \textcolor{thirdcolor}{0.93}
        & 0.80 & \textcolor{secondcolor}{0.94}
        & 0.67 & 0.91 & 0.78 & 0.79
        & 0.92 & \textcolor{bestcolor}{0.96} \\
        
        & LPIPS$\downarrow$
        & 0.17 & 0.15 & \textcolor{thirdcolor}{0.10}
        & 0.27 & \textcolor{secondcolor}{0.10}
        & 0.34 & 0.14 & 0.24 & 0.24
        & 0.11 & \textcolor{bestcolor}{0.07} \\

        & Depth L1$\downarrow$
        & 66.73 & 26.77 & 26.37 & 53.69 & \textcolor{thirdcolor}{5.45} & 68.44 & 59.20 & 43.56 & 45.12 & \textcolor{secondcolor}{4.50} & \textcolor{bestcolor}{2.20} \\

        \bottomrule

    \end{tabular*}
    \endgroup
\end{table*}

\begin{table*}[t]
    \centering
    \caption{Quantitative comparison on Blender data.}
    \label{tab:Blender_report}

    \begingroup
    \footnotesize
    \renewcommand{\arraystretch}{0.95}
    \setlength{\tabcolsep}{3pt}

    \begin{tabular*}{\textwidth}{
        @{\extracolsep{\fill}}l|c|*{11}{c}@{}
    }
        \toprule
        \textbf{Sequence} & \textbf{Metric}
        & \textbf{SplaTAM}
        & \textbf{MonoGS}
        & \textbf{DeSplat}
        & \textbf{DeGauss}
        & \textbf{WildGS}
        & \textbf{GaME}
        & \textbf{O-SCD}
        & \textbf{Flow4DGS}
        & \textbf{4DGS}
        & \shortstack{\textbf{Ours}\\\textbf{(Online)}}
        & \shortstack{\textbf{Ours}\\\textbf{(Offline)}} \\
        \midrule

        \multirow{4}{*}{kitchen-box}
        & PSNR$\uparrow$ & 19.46 & 16.15 & 17.84 & 16.27 & 17.65 & 13.38 & 19.37 & 19.55 & \textcolor{thirdcolor}{19.56} & \textcolor{secondcolor}{27.31} & \textcolor{bestcolor}{32.45} \\
        & SSIM$\uparrow$ & 0.88 & 0.83 & 0.89 & 0.78 & 0.90 & 0.75 & 0.88 & \textcolor{thirdcolor}{0.91} & 0.90 & \textcolor{secondcolor}{0.92} & \textcolor{bestcolor}{0.97} \\
        & LPIPS$\downarrow$ & 0.15 & 0.22 & 0.16 & 0.27 & 0.15 & 0.28 & 0.18 & \textcolor{thirdcolor}{0.10} & 0.11 &  \textcolor{secondcolor}{0.08} & \textcolor{bestcolor}{0.03}\\
        & Depth L1$\downarrow$ & 36.45 & 47.55 & 58.77 & 61.39
        & 41.44 & 91.84 & 122.48 & 25.41
        & \textcolor{thirdcolor}{25.13}
        & \textcolor{secondcolor}{18.44}
        & \textcolor{bestcolor}{15.81} \\
        \midrule

        \multirow{4}{*}{kitchen-furniture}
        & PSNR$\uparrow$ & 18.25 & 14.45 & 16.52 & 16.41 & 21.41 & 13.80 & 19.20 & 20.65 & \textcolor{thirdcolor}{22.74} & \textcolor{secondcolor}{29.75} & \textcolor{bestcolor}{34.66} \\
        & SSIM$\uparrow$ & 0.84 & 0.72 & 0.86 & 0.74 & 0.88 & 0.77 & 0.83 & \textcolor{thirdcolor}{0.92} & 0.91 & \textcolor{secondcolor}{0.93} & \textcolor{bestcolor}{0.97} \\
        & LPIPS$\downarrow$ & 0.21 & 0.29 & 0.15 & 0.29 & 0.13 & 0.26 & 0.20 & 0.09 & \textcolor{thirdcolor}{0.08} & \textcolor{secondcolor}{0.06} & \textcolor{bestcolor}{0.01}  \\
        & Depth L1$\downarrow$ & 52.89 & 65.15 & 80.77 & 82.98
        & 39.72 & 83.52 & 166.48 & 22.68
        & \textcolor{thirdcolor}{20.71}
        & \textcolor{secondcolor}{18.68}
        & \textcolor{bestcolor}{16.08} \\
        \midrule

        \multirow{4}{*}{living-box}
        & PSNR$\uparrow$ & 20.14 & 18.87 & 18.61 & 15.58 & 19.84 & 17.02 & 20.86 & 21.66 & \textcolor{thirdcolor}{21.61} & \textcolor{secondcolor}{25.00} & \textcolor{bestcolor}{26.03} \\
        & SSIM$\uparrow$ & 0.84 & 0.88 & 0.90 & 0.57 & \textcolor{bestcolor}{0.92} & 0.69 & \textcolor{secondcolor}{0.91} & 0.86 & 0.86 & 0.87& \textcolor{bestcolor}{0.92} \\
        & LPIPS$\downarrow$ & 0.26 & 0.16 & 0.13 & 0.61 & \textcolor{thirdcolor}{0.12} & 0.29 & 0.13 & 0.14 & 0.16 & \textcolor{secondcolor}{0.11} & \textcolor{bestcolor}{0.05} \\
        & Depth L1$\downarrow$ & 56.31 & 43.31 & 97.39 & 219.86
        & \textcolor{thirdcolor}{21.05} & 93.16 & 167.84 & 29.97
        & 30.71
        & \textcolor{secondcolor}{13.76}
        & \textcolor{bestcolor}{12.20} \\
        \midrule

        \multirow{4}{*}{living-furniture}
        & PSNR$\uparrow$ & 21.09 & 21.35 & 21.25 & 17.28 & 21.66 & 17.45 & 22.19 & \textcolor{thirdcolor}{22.48} & 22.40 & \textcolor{secondcolor}{23.64} & \textcolor{bestcolor}{26.01} \\
        & SSIM$\uparrow$ & 0.83 & 0.88 &  \textcolor{secondcolor}{0.89} & 0.60 & \textcolor{secondcolor}{0.89} & 0.73 & \textcolor{secondcolor}{0.89} & \textcolor{secondcolor}{0.89} & \textcolor{secondcolor}{0.89} & 0.88 & \textcolor{bestcolor}{0.92} \\
        & LPIPS$\downarrow$ & 0.27 & 0.13 & \textcolor{thirdcolor}{0.13} & 0.59 & \textcolor{thirdcolor}{0.13} & 0.26 & 0.14 & \textcolor{secondcolor}{0.12} & \textcolor{thirdcolor}{0.13} &  0.14 & \textcolor{bestcolor}{0.10} \\
        & Depth L1$\downarrow$ & 59.71 & 40.07 & 99.42 & 180.00
        & 28.83 & 91.11 & 149.20
        & \textcolor{thirdcolor}{26.96}
        & \textcolor{secondcolor}{26.56}
        & 23.79
        & \textcolor{bestcolor}{17.51} \\
        \midrule

        \multirow{4}{*}{barbershop-box}
        & PSNR$\uparrow$ & 15.19 & 14.94 & 14.33 & 7.02 & 14.34 & 14.55 & 14.84 & 20.56 & \textcolor{thirdcolor}{22.53} & \textcolor{bestcolor}{29.86} & \textcolor{secondcolor}{27.28} \\
        & SSIM$\uparrow$ & 0.76 & 0.79 & 0.77 & 0.11 & 0.78 & 0.69 & 0.79 & 0.88 & \textcolor{thirdcolor}{0.91} & \textcolor{secondcolor}{0.93} & \textcolor{bestcolor}{0.95} \\
        & LPIPS$\downarrow$ & 0.41 & 0.38 & 0.39 & 0.96 & 0.40 & 0.35 & 0.40 & 0.15 & \textcolor{thirdcolor}{0.14} & \textcolor{secondcolor}{0.07} & \textcolor{bestcolor}{0.05} \\
        & Depth L1$\downarrow$ & 160.80 & 121.10 & 139.62 & 292.74
        & 105.68 & 110.58 & 170.59 & 15.24
        & \textcolor{thirdcolor}{10.18}
        & \textcolor{secondcolor}{3.73}
        & \textcolor{bestcolor}{2.05} \\
        \midrule

        \multirow{4}{*}{barbershop-furniture}
        & PSNR$\uparrow$& 22.69 & 23.39 & 21.39 & 19.24 & 19.31 & 23.32 & 21.73 & \textcolor{thirdcolor}{25.91} & 25.15 & \textcolor{bestcolor}{29.93} & \textcolor{secondcolor}{28.19} \\
        & SSIM$\uparrow$ & 0.88 & 0.89 & 0.91 & 0.65 & 0.87 & 0.90 & 0.89 & \textcolor{thirdcolor}{0.94} & 0.93 & \textcolor{secondcolor}{0.95} & \textcolor{bestcolor}{0.96} \\
        & LPIPS$\downarrow$ & 0.18 & 0.13 & \textcolor{thirdcolor}{0.11} & 0.42 & 0.15 & 0.12 & 0.15 & \textcolor{thirdcolor}{0.07} & \textcolor{thirdcolor}{0.11} & \textcolor{bestcolor}{0.05} & \textcolor{bestcolor}{0.05} \\
        & Depth L1$\downarrow$ & 23.05 & 29.37 & 24.26 & 83.88
        & 23.88 & 8.13 & 40.72 & 8.00
        & \textcolor{thirdcolor}{7.63}
        & \textcolor{secondcolor}{1.84}
        & \textcolor{bestcolor}{1.77} \\
        \midrule

        \multirow{4}{*}{classroom-box}
        & PSNR$\uparrow$ & 19.18 & 18.64 & 17.82 & 10.31 & 17.86 & 14.91 & 18.55 & 19.98 & \textcolor{thirdcolor}{20.00} & \textcolor{secondcolor}{21.04} & \textcolor{bestcolor}{23.68} \\
        & SSIM$\uparrow$ & 0.79 & \textcolor{thirdcolor}{0.84} &\textcolor{secondcolor}{ 0.86} & 0.41 & \textcolor{secondcolor}{0.86} & 0.60 & 0.83 & 0.80 & 0.82 & 0.80 & \textcolor{bestcolor}{0.87} \\
        & LPIPS$\downarrow$ & 0.39 & \textcolor{thirdcolor}{0.30} & \textcolor{thirdcolor}{0.30} & 0.80 & 0.31 & 0.45 & 0.38 & 0.30 & 0.34 & \textcolor{secondcolor}{0.30} & \textcolor{bestcolor}{0.27} \\
        & Depth L1$\downarrow$ & 133.66 & 83.97 & 103.58 & 194.21
        & 75.31 & 105.62 & 141.02 & 50.93
        & \textcolor{secondcolor}{49.22}
        & \textcolor{thirdcolor}{49.45}
        & \textcolor{bestcolor}{27.37} \\
        \midrule

        \multirow{4}{*}{classroom-furniture}
        & PSNR$\uparrow$ & 23.32 & 21.58 & 23.78 & 21.12 & 23.34 & 25.08 & 23.29 & \textcolor{secondcolor}{27.14} & \textcolor{thirdcolor}{26.45} & \textcolor{bestcolor}{29.25} & 26.04 \\
        & SSIM$\uparrow$ & 0.87 & 0.84 & 0.89 & 0.74 & 0.88 & 0.91 & 0.85 & 0.93 & \textcolor{thirdcolor}{0.93} & \textcolor{secondcolor}{0.93} & \textcolor{bestcolor}{0.94} \\
        & LPIPS$\downarrow$ & 0.17 & 0.17 & 0.13 & 0.33 & 0.15 & \textcolor{thirdcolor}{0.09} & 0.23 & \textcolor{thirdcolor}{0.09} & 0.11 & \textcolor{bestcolor}{0.06} & \textcolor{secondcolor}{0.07} \\
        & Depth L1$\downarrow$ & 22.53 & 29.50 & 34.11 & 69.67
        & 19.76 & 3.36 & 61.69 & 3.48
        & \textcolor{thirdcolor}{3.21}
        & \textcolor{secondcolor}{1.39}
        & \textcolor{bestcolor}{1.11} \\
        \midrule

        \multirow{4}{*}{Average}
        & PSNR$\uparrow$ & 19.92 & 18.67 & 18.94 & 15.40 & 19.43 & 17.44 & 20.00 & 22.24 & \textcolor{thirdcolor}{22.56} & \textcolor{secondcolor}{26.97} & \textcolor{bestcolor}{28.04} \\
        & SSIM$\uparrow$ & 0.84 & 0.83 & 0.87 & 0.58 & 0.87 & 0.76 & 0.86 & \textcolor{thirdcolor}{0.89} & 0.89 & \textcolor{secondcolor}{0.90} & \textcolor{bestcolor}{0.94} \\
        & LPIPS$\downarrow$ & 0.26 & 0.22 & 0.19 & 0.53 & 0.19 & 0.26 & 0.23 & \textcolor{thirdcolor}{0.13} & 0.15 & \textcolor{secondcolor}{0.11} & \textcolor{bestcolor}{0.08} \\
        & Depth L1$\downarrow$
        & 68.17 & 57.50 & 79.74 & 148.09 & 44.46 & 73.41 & 127.50 & 22.83 & \textcolor{thirdcolor}{21.67} & \textcolor{secondcolor}{16.39} & \textcolor{bestcolor}{11.74}\\
        \bottomrule

    \end{tabular*}
    \endgroup
\end{table*}

\end{document}